\documentclass{article}
\usepackage{aa-report}
\title{\model{mini}: \\A Small Open-Weight Mixture-of-Experts Model}
\author{Aleph Alpha}
\date{December 12, 2026}
\AAAuthorNote{See \hyperref[sec:contributors]{Contributors} for the full author list.}

\hypersetup{pdfcreationdate={D:20261212000000+01'00'}, pdfmoddate={D:20261212000000+01'00'}}
\ifdefined\pdftrailerid\pdftrailerid{D:20261212000000+01'00'}\fi
\ifdefined\pdfsuppressptexinfo\pdfsuppressptexinfo=15\fi
\ExplSyntaxOn
\AddToHook{begindocument/before}
  {
    \bool_lazy_and:nnT
      { ! \file_if_exist_p:n { \c_sys_jobname_str .aux } }
      { \file_if_exist_p:n { crossrefs.aux } }
      {
        \ior_open:Nn \g_tmpa_ior { crossrefs.aux }
        \iow_open:Nn \g_tmpa_iow { \c_sys_jobname_str .aux }
        \ior_str_map_inline:Nn \g_tmpa_ior { \iow_now:Nn \g_tmpa_iow {#1} }
        \iow_close:N \g_tmpa_iow
        \ior_close:N \g_tmpa_ior
      }
  }
\ExplSyntaxOff
\begin{document}

\maketitle

\begin{abstract}
  \setlength{\parskip}{0.35em}\setlength{\parfillskip}{0pt plus .75\linewidth}%
  \noindent We introduce \model{mini}, an English--German \ac{MoE} transformer with \num{\modelMiniTotalParams}B total and \num{\modelMiniActiveParams}B active parameters per token.
\model{mini} downscales the architecture of our previously released \model{1} and is trained with an updated version of the recipe of \model{1.1}.
\release{base} trains on \num{12}T tokens across pre-training, mid-training and long-context extension.
It acts as the starting point for supervised fine-tuning and subsequent \ac{RL}.
We open-source the model across all stages, providing strong final checkpoints as well as intermediate ones covering the full training pipeline.
We release all checkpoints under the Apache 2.0 licence.%
\footnote{The checkpoints are available at \bienenelfeminihfurl.}
After both pre-training and post-training, \model{mini} has the highest \score{Overall} score of all evaluated \ac{MoE} and dense models of similar size.
We also showcase uses of \model{mini} as a proxy for \ac{SFT} and \ac{RL} experiments during the development of \model{1} and \model{1.1}.
This release aims to support research on language models, in particular \ac{MoE} models, by providing a capable model that serves on a single GPU and trains with \ac{RL} on a single node.

\begin{figure}[!b]
  \centering
  \includegraphics{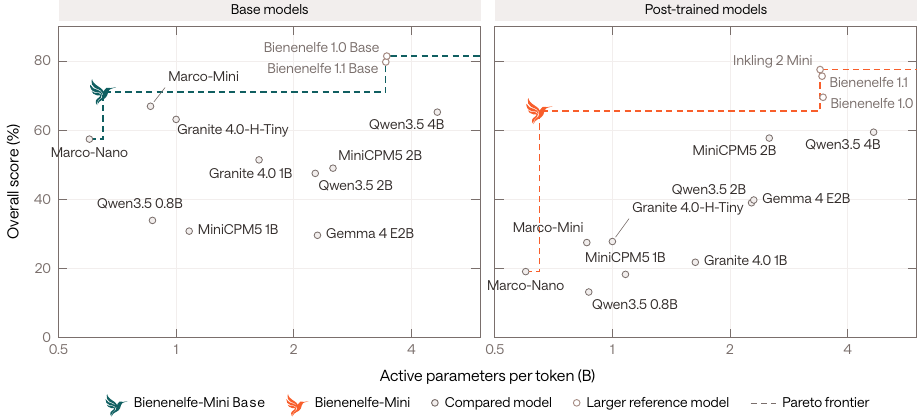}
  \caption{
    \score{Overall} score of \release{base}, \release{rl} and several open models against active model parameters per
    token for base models (left) and post-trained models (right).
    Active parameters are shown on a logarithmic scale.
    The dashed line represents the best performance of any model up to that number of active parameters.
    The two panels average different benchmarks (\cref{sec:pre-training-evaluation,sec:post-training-evaluation}), so their scores are not comparable.
  }
  \label{fig:overview}
\end{figure}
\end{abstract}
\acresetall

\section{Introduction}
\label{sec:introduction}

\begin{figure}[tb]
  \centering
  \includegraphics{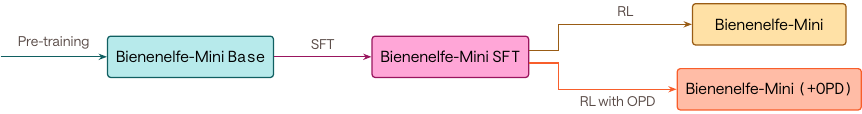}
  \caption{Hierarchy of main \model{mini} release checkpoints.
    \release{base} is trained from scratch and used as the starting point for \release{sft}.
    \release{rl} and \release{opd} both start from \release{sft}.
    For \release{base}, \release{rl} and \release{opd}, we also provide intermediate training checkpoints.
    All checkpoints are released under the Apache 2.0 licence.
  }
  \label{fig:post-training-stages}
\end{figure}

Recent advances in language models show an increasing divide between industrial labs and academic research.
While the former rely on large amounts of compute to train general-purpose models at the trillion-parameter scale~\parencite{kimiteam2025k2,deepseekai2026deepseekv4}, the latter tends to focus on moderately sized experiments aimed at improving our understanding of the principles behind language models.
To this end, researchers usually rely on small-scale, permissively licensed models across different training stages~\parencite{biderman2023pythia, groeneveld2024olmo, muennighoff2025olmoe}, allowing them to focus on the part of training they are interested in.
We add \model{mini} to these releases.
It is an English--German \ac{MoE} model whose architecture mirrors that of \model{1}~\parencite{alephalpha2026bienenelfe}, scaled down to \num{\modelMiniTotalParams}B total and \num{\modelMiniActiveParams}B active parameters per token (\cref{sec:architecture}).
\model{mini} is trained on a slightly updated version of the \model{1.1} recipe~\parencite{alephalpha2026bienenelfe11}, using \num{12}T tokens during pre-training and a rich mix of data and environments for its \ac{SFT} and \ac{RL} stages.
We release several checkpoints across these training stages on Hugging Face\footnote{\bienenelfeminihfurl} under the Apache 2.0 licence, and note that \model{mini} can be served with vLLM~\parencite{kwon2023vllm} through our inference plugin.\footnote{\inferenceurl} \Cref{fig:post-training-stages} shows the main checkpoints and their lineage.
We additionally provide intermediate checkpoints for \release{base}, \release{rl} and \release{opd} across training steps to allow researchers to study training dynamics and interface with the model at a stage of their choosing.

The \model{} family stands for efficient and sovereign language models at the Pareto frontier of quality against active parameters per token.
\model{} models feature an English--German tokeniser and a pre-training mix with \qty{21.3}{\percent} German tokens, making them bilingual by design.
They are built in Germany, trained in Germany and Finland, and developed in line with the applicable regulation such as the EU AI Act, the \ac{GPAI} Code of Practice, the \ac{GDPR} and copyright law.

\begin{figure}[tb]
  \centering
  \includegraphics{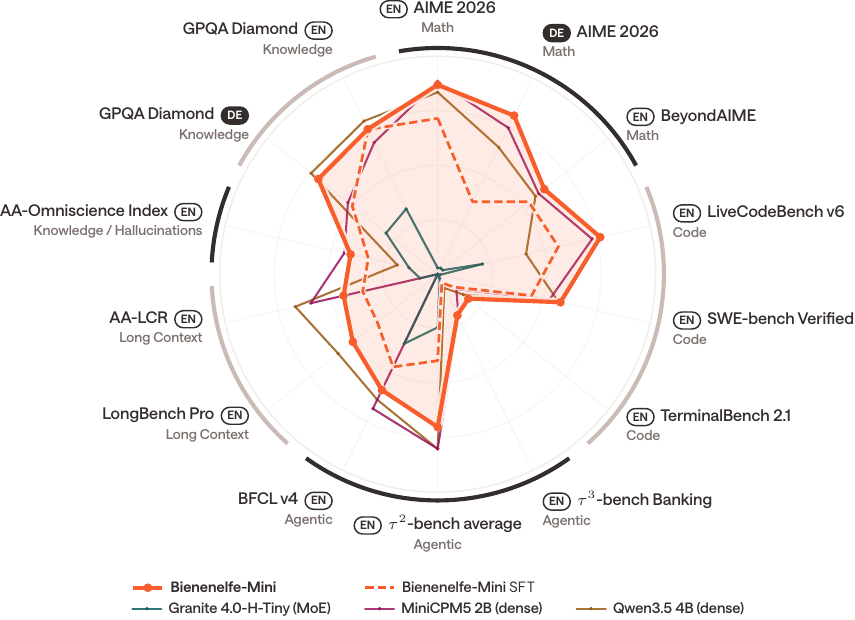}
  \caption{ Post-training benchmark scores of \release{rl}, \release{sft} and three representative open models across six benchmark categories.
    As baselines, we select the model with the highest \score{Overall} score in each of three weight classes: small \ac{MoE} models, dense models with 1.6--2.5B and dense models with 4B active parameters.
    The scale runs from \qty{0}{\percent} at the centre to \qty{100}{\percent} at the outer ring, except for the AA-Omniscience Index, which runs from \num{-100} to \num{100}.
    The \taubench{2} average is the mean of its Telecom, Retail and Airline domains.
    A model scores zero on a benchmark that does not fit in its context window (\cref{app:missing-scores}).
    This applies to Granite 4.0-H-Tiny and MiniCPM5 2B on LongBench Pro.
  }
  \label{fig:intro-spider}
\end{figure}

\Cref{fig:overview} compares the final pre- and post-trained \model{mini} checkpoints, \release{base} and \release{rl}, with several open models.
Both checkpoints lie on the Pareto frontier of \score{Overall} score against active parameters per token, with \score{Overall} as defined in \cref{sec:pre-training-evaluation,sec:post-training-evaluation}.
\Cref{fig:intro-spider} shows scores on a selection of post-training benchmarks.
\Cref{app:evaluation} details the evaluation protocol for pre- and post-training.

This report acts as a concise resource for \model{mini}.
We refer to the \model{1} technical report~\parencite{alephalpha2026bienenelfe} and the \model{1.1} blog post~\parencite{alephalpha2026bienenelfe11} for further technical details.
\model{mini} evolved from downscaled proxy models behind the pre-training ablations of \model{1}, but continues its pre-training well beyond the \ac{TPP} budget of those proxies.
The resulting \release{base} is a capable base model in its own right.
It facilitates comparatively cheap post-training experiments, allowing us to shape and validate the \ac{SFT} and \ac{RL} design decisions for our models at a comparatively small scale.
\Cref{sec:pre-training} describes this origin, and \cref{sec:sft,sec:rl} show to what extent experiments on \model{mini} carried over to the larger \model{1} and \model{1.1} models for \ac{SFT} and \ac{RL}, respectively.
\cref{app:hardware} further estimates the hardware needed to serve \model{mini} and to train it with \ac{RL} on a single node.
We hope that \model{mini} checkpoints provide researchers with a useful starting point for their studies and experiments.

To summarise, we (i) release several \model{mini} checkpoints across its training stages, providing researchers with a small \ac{MoE} model tailored to their area of interest, (ii) show that \release{base} and \release{rl} have the highest \score{Overall} score among the compared open \ac{MoE} models of their size and dense models with more than six times as many active parameters, and (iii) provide case studies of how \model{mini} was used as a post-training proxy during the development of both \model{1} and \model{1.1}.

\section{Architecture and Pre-Training}
\label{sec:pre-training}

\subsection{Architecture}
\label{sec:architecture}

The architecture of \model{mini} is designed to allow for cheap pre-training and repeated mid-training and long-context experiments, while still being expressive enough to be a meaningful proxy of larger models.
Starting from \model{1}'s architecture, we scale down width by a factor of \num{2.5}, leaving everything else, including depth, unchanged.
\model{mini} thus closely matches the scale-M proxy model architecture used in \model{1} pre-training ablations~\parencite[Table~3]{alephalpha2026bienenelfe}.
\Cref{tab:architecture} in \cref{app:architecture} provides a detailed breakdown and comparison to \model{1}.
Since only \ac{SWA} layers apply \ac{RoPE}, and full-attention layers use no positional encoding, \model{mini} can in principle process sequences of arbitrary length.
We train on sequences of up to \num{256}k tokens depending on the training stage, and estimate hardware requirements to serve it at this length in \cref{app:hardware}.

\subsection{Pre-Training}
\label{sec:pre-training-setup}

\paragraph{Data}

\model{mini} copies the \model{1} pre-training stages and data mix, using fewer tokens in each stage.
Its first \num{3.2}T pre-training tokens roughly match the \num{250}~\ac{TPP} used for \model{1}.
Checkpoints of this stage served as the proxy model for the mid-training data ablations of \model{1}~\parencite{alephalpha2026bienenelfe}.
Continued pre-training then extends this stage to \num{10}T tokens, roughly triple the \ac{TPP} of \model{1}, making \release{base} a capable model in its own right and a strong starting point for post-training.
Mid-training adds \num{2}T tokens, before the long-context extension to sequences of \num{256}k tokens trains on a final \num{100}B tokens.
\release{base} is a uniform merge~\parencite{wortsman2022soups,li2025modelmerging} of the last \num{20} checkpoints.
These checkpoints include \num{3} long-context checkpoints \num{33}B tokens apart and \num{17} mid-training checkpoints \num{42}B tokens apart.
In total, the four pre-training stages take about \num{54}k B200 GPU-hours, as detailed in \cref{tab:training-compute} in \cref{app:training-compute}.

\paragraph{Hyperparameters}
\model{mini} uses the pre-training hyperparameters of \model{1}, except for the learning rate and the global batch size, whose optimal values change with scale.
The optimal learning rate depends on both the model size and the token horizon, whereas our experiments confirm that the optimal global batch size depends solely on the token horizon~\parencite{bergsma2025powerlines}.
We therefore sweep both parameters on a separate proxy model.
\ac{muP}~\parencite{yang2022tensor} then adjusts the learning rate to the difference in width.
For the token horizon, we fit a power law on the proxy sweeps and extrapolate to the initial \num{3.2}T-token pre-training horizon.
For the remaining \num{6.8}T pre-training tokens, we raise the global batch size by a factor of \num{4} to accommodate the longer token horizon and to spread training efficiently over more GPUs.
\Cref{app:hyperparameters} lists the optimiser settings for all stages, as well as recommended settings for continued training from a \model{mini} checkpoint.

\begin{table}[!tbp]
  \centering
  \scriptsize
  \setlength{\tabcolsep}{3pt}
  \setlength{\aboverulesep}{0pt}
  \setlength{\belowrulesep}{0pt}
  \renewcommand{\arraystretch}{1.25}
  \begin{tabular}{l!{\color{AABorder}\vrule width 0.4pt}>{\columncolor{AAScoreHighlight}}rrrr!{\color{AABorder}\vrule width 0.4pt}rr!{\color{AABorder}\vrule width 1.5pt}rr!{\color{AABorder}\vrule width 0.4pt}rrrr!{\color{AABorder}\vrule width 0.4pt}r}
    \toprule
    Type
    & \multicolumn{6}{c!{\color{AABorder}\vrule width 1.5pt}}{\acs{MoE}}
    & \multicolumn{7}{c}{Dense} \\
    Active Parameters
    & \multicolumn{4}{c!{\color{AABorder}\vrule width 0.4pt}}{0.6--1B}
    & \multicolumn{2}{c!{\color{AABorder}\vrule width 1.5pt}}{\dimmed{3--4B}}
    & \multicolumn{2}{c!{\color{AABorder}\vrule width 0.4pt}}{0.8--1.1B}
    & \multicolumn{4}{c!{\color{AABorder}\vrule width 0.4pt}}{1.6--2.5B}
    & \multicolumn{1}{c}{4B} \\
    \cmidrule(lr){2-5} \cmidrule(lr){6-7} \cmidrule(lr){8-9} \cmidrule(lr){10-13} \cmidrule(lr){14-14}
    & \rotatebox{90}{\release{base}\hspace{3pt}}
    & \rotatebox{90}{Marco-Nano\hspace{3pt}}
    & \rotatebox{90}{Marco-Mini\hspace{3pt}}
    & \rotatebox{90}{Granite 4.0-H-Tiny\hspace{3pt}}
    & \dimmed{\rotatebox{90}{\basemodel{1.1}\hspace{3pt}}}
    & \dimmed{\rotatebox{90}{\basemodel{1}\hspace{3pt}}}
    & \rotatebox{90}{Qwen3.5 0.8B\hspace{3pt}}
    & \rotatebox{90}{MiniCPM5 1B\hspace{3pt}}
    & \rotatebox{90}{Granite 4.0 1B\hspace{3pt}}
    & \rotatebox{90}{Qwen3.5 2B\hspace{3pt}}
    & \rotatebox{90}{Gemma 4 E2B\hspace{3pt}}
    & \rotatebox{90}{MiniCPM5 2B\hspace{3pt}}
    & \rotatebox{90}{Qwen3.5 4B\hspace{3pt}} \\
    \midrule
    \addlinespace[2pt]
    \rowcolor{AAScoreOverall}\textit{Overall}
    & \cellcolor{AAScoreHighlightOverall}\avg{\champion{71.0}}
    & \avg{57.4}
    & \avg{66.9}
    & \avg{63.1}
    & \avg{\dimmed{79.7}}
    & \avg{\dimmed{81.4}}
    & \avg{\groupbest{33.9}}
    & \avg{30.8}
    & \avg{\groupbest{51.4}}
    & \avg{47.5}
    & \avg{29.6}
    & \avg{49.0}
    & \avg{65.2} \\
    \rowcolor{AAScoreOverall}\textit{Overall (EN)}
    & \cellcolor{AAScoreHighlightOverall}\avg{\champion{70.3}}
    & \avg{58.8}
    & \avg{66.7}
    & \avg{63.7}
    & \avg{\dimmed{79.5}}
    & \avg{\dimmed{81.2}}
    & \avg{\groupbest{34.7}}
    & \avg{33.8}
    & \avg{\groupbest{53.6}}
    & \avg{48.0}
    & \avg{29.8}
    & \avg{52.9}
    & \avg{64.0} \\
    \rowcolor{AAScoreOverall}\textit{Overall (DE)}
    & \cellcolor{AAScoreHighlightOverall}\avg{\champion{71.6}}
    & \avg{56.1}
    & \avg{67.2}
    & \avg{62.5}
    & \avg{\dimmed{79.9}}
    & \avg{\dimmed{81.6}}
    & \avg{\groupbest{33.1}}
    & \avg{27.7}
    & \avg{\groupbest{49.2}}
    & \avg{47.0}
    & \avg{29.4}
    & \avg{45.1}
    & \avg{66.3} \\
    \midrule
    \rowcolor{AAScoreCategory}\bfseries General Knowledge
    & \cellcolor{AAScoreHighlightCategory}
    &
    &
    &
    &
    &
    &
    &
    &
    &
    &
    &
    &  \\
    \textit{Average (EN)}
    & \avg{71.5}
    & \avg{63.0}
    & \avg{\champion{73.5}}
    & \avg{69.1}
    & \avg{\dimmed{80.9}}
    & \avg{\dimmed{81.3}}
    & \avg{\groupbest{49.4}}
    & \avg{44.0}
    & \avg{60.0}
    & \avg{60.7}
    & \avg{58.9}
    & \avg{\groupbest{61.4}}
    & \avg{73.0} \\
    \textit{Average (DE)}
    & \avg{72.9}
    & \avg{60.2}
    & \avg{\groupbest{73.8}}
    & \avg{65.8}
    & \avg{\dimmed{82.8}}
    & \avg{\dimmed{82.7}}
    & \avg{\groupbest{49.5}}
    & \avg{38.0}
    & \avg{52.7}
    & \avg{\groupbest{61.4}}
    & \avg{59.3}
    & \avg{59.9}
    & \avg{\best{75.1}} \\
    MMLU (EN)
    & 70.9
    & 65.2
    & \groupbest{73.0}
    & 68.8
    & \dimmed{80.3}
    & \dimmed{81.0}
    & \groupbest{55.2}
    & 44.4
    & 59.6
    & 65.1
    & 59.9
    & \groupbest{67.0}
    & \best{76.9} \\
    Global MMLU (DE)
    & 66.1
    & 58.2
    & \groupbest{68.9}
    & 62.5
    & \dimmed{77.1}
    & \dimmed{77.5}
    & \groupbest{47.9}
    & 37.5
    & 49.8
    & \groupbest{56.8}
    & 52.3
    & 55.5
    & \best{71.0} \\
    ARC (EN)
    & 90.5
    & 86.3
    & \groupbest{92.4}
    & 90.0
    & \dimmed{95.8}
    & \dimmed{95.7}
    & \groupbest{77.6}
    & 59.4
    & 82.1
    & \groupbest{88.5}
    & 80.1
    & 86.8
    & \best{95.3} \\
    ARC (DE)
    & 89.9
    & 83.6
    & \groupbest{92.2}
    & 88.2
    & \dimmed{96.3}
    & \dimmed{96.4}
    & \groupbest{68.4}
    & 46.8
    & 73.4
    & \groupbest{83.8}
    & 75.8
    & 80.6
    & \best{94.5} \\
    PIQA (EN)
    & 80.1
    & 75.4
    & \groupbest{85.0}
    & 77.5
    & \dimmed{89.4}
    & \dimmed{89.6}
    & \groupbest{66.0}
    & 57.1
    & 73.5
    & 75.8
    & 68.2
    & \groupbest{76.9}
    & \best{86.5} \\
    PIQA (DE)
    & 91.2
    & 80.9
    & \groupbest{94.1}
    & 88.5
    & \dimmed{97.0}
    & \dimmed{96.8}
    & \groupbest{70.7}
    & 57.9
    & 75.9
    & \groupbest{83.7}
    & 78.9
    & 81.9
    & \best{94.5} \\
    HellaSwag (EN)
    & 75.7
    & 69.3
    & 78.0
    & \champion{78.3}
    & \dimmed{83.2}
    & \dimmed{83.1}
    & 54.9
    & \groupbest{56.2}
    & 70.8
    & 67.0
    & \groupbest{74.4}
    & 68.6
    & 76.3 \\
    HellaSwag (DE)
    & \champion{75.2}
    & 45.0
    & 70.2
    & 59.5
    & \dimmed{89.6}
    & \dimmed{86.9}
    & \groupbest{37.8}
    & 29.3
    & 39.5
    & 51.9
    & \groupbest{65.6}
    & 49.4
    & 69.3 \\
    MMLU-Pro (EN)
    & \groupbest{47.7}
    & 37.1
    & 47.5
    & 34.9
    & \dimmed{59.3}
    & \dimmed{61.1}
    & \groupbest{22.0}
    & 21.5
    & 30.5
    & 33.7
    & 28.5
    & \groupbest{40.0}
    & \best{48.8} \\
    MMLU-ProX (DE)
    & 42.1
    & 33.3
    & \groupbest{43.5}
    & 30.3
    & \dimmed{54.2}
    & \dimmed{55.7}
    & \groupbest{22.4}
    & 18.6
    & 24.7
    & 30.7
    & 23.7
    & \groupbest{32.1}
    & \best{45.9} \\
    TriviaQA
    & 63.9
    & 44.9
    & 64.9
    & \champion{65.0}
    & \dimmed{77.4}
    & \dimmed{77.4}
    & 20.4
    & \groupbest{25.4}
    & \groupbest{43.6}
    & 33.9
    & 42.3
    & 29.0
    & 54.0 \\
    \midrule
    \rowcolor{AAScoreCategory}\bfseries Math
    & \cellcolor{AAScoreHighlightCategory}
    &
    &
    &
    &
    &
    &
    &
    &
    &
    &
    &
    &  \\
    \textit{Average (EN)}
    & \avg{\champion{77.0}}
    & \avg{68.3}
    & \avg{75.5}
    & \avg{57.1}
    & \avg{\dimmed{83.6}}
    & \avg{\dimmed{85.3}}
    & \avg{\groupbest{32.9}}
    & \avg{29.0}
    & \avg{46.8}
    & \avg{49.2}
    & \avg{10.9}
    & \avg{\groupbest{53.6}}
    & \avg{66.8} \\
    \textit{Average (DE)}
    & \avg{\champion{70.7}}
    & \avg{58.3}
    & \avg{70.3}
    & \avg{52.8}
    & \avg{\dimmed{74.7}}
    & \avg{\dimmed{76.9}}
    & \avg{\groupbest{25.4}}
    & \avg{18.0}
    & \avg{40.3}
    & \avg{\groupbest{42.5}}
    & \avg{8.8}
    & \avg{35.6}
    & \avg{65.9} \\
    GSM8K (EN)
    & \groupbest{81.1}
    & 71.0
    & 78.3
    & 71.4
    & \dimmed{88.2}
    & \dimmed{90.5}
    & \groupbest{44.3}
    & 35.7
    & 61.4
    & \groupbest{66.5}
    & 16.3
    & 57.7
    & \best{83.5} \\
    GSM8K Platinum (DE)
    & \champion{82.1}
    & 66.4
    & 75.7
    & 65.9
    & \dimmed{89.1}
    & \dimmed{90.6}
    & \groupbest{31.7}
    & 24.8
    & \groupbest{52.9}
    & 52.9
    & 12.8
    & 50.3
    & 79.2 \\
    MATH Minerva (EN)
    & \champion{73.0}
    & 65.5
    & 72.7
    & 42.7
    & \dimmed{79.0}
    & \dimmed{80.1}
    & 21.6
    & \groupbest{22.2}
    & 32.2
    & 32.0
    & 5.4
    & \groupbest{49.4}
    & 50.1 \\
    MATH Minerva (DE)
    & 59.2
    & 50.2
    & \champion{64.8}
    & 39.6
    & \dimmed{60.4}
    & \dimmed{63.2}
    & \groupbest{19.0}
    & 11.3
    & 27.6
    & \groupbest{32.2}
    & 4.8
    & 21.0
    & 52.5 \\
    \midrule
    \rowcolor{AAScoreCategory}\bfseries Code
    & \cellcolor{AAScoreHighlightCategory}
    &
    &
    &
    &
    &
    &
    &
    &
    &
    &
    &
    &  \\
    \textit{Average (EN)}
    & \avg{62.4}
    & \avg{45.2}
    & \avg{51.1}
    & \avg{\champion{65.0}}
    & \avg{\dimmed{73.9}}
    & \avg{\dimmed{77.0}}
    & \avg{21.9}
    & \avg{\groupbest{28.6}}
    & \avg{\groupbest{54.1}}
    & \avg{34.2}
    & \avg{19.6}
    & \avg{43.7}
    & \avg{52.3} \\
    \textit{Average (DE)}
    & \avg{\champion{71.3}}
    & \avg{49.7}
    & \avg{57.4}
    & \avg{68.9}
    & \avg{\dimmed{82.1}}
    & \avg{\dimmed{85.3}}
    & \avg{24.5}
    & \avg{\groupbest{27.0}}
    & \avg{\groupbest{54.5}}
    & \avg{37.1}
    & \avg{20.2}
    & \avg{39.8}
    & \avg{58.0} \\
    HumanEval (EN)
    & 68.6
    & 48.4
    & 55.2
    & \champion{70.5}
    & \dimmed{83.5}
    & \dimmed{86.5}
    & 19.1
    & \groupbest{26.4}
    & \groupbest{57.7}
    & 33.8
    & 16.7
    & 47.2
    & 54.3 \\
    HumanEval (DE)
    & \champion{68.8}
    & 43.7
    & 52.7
    & 65.1
    & \dimmed{82.2}
    & \dimmed{89.2}
    & 20.5
    & \groupbest{22.4}
    & \groupbest{48.5}
    & 33.1
    & 16.4
    & 39.6
    & 53.8 \\
    MBPP (EN)
    & 56.2
    & 41.9
    & 47.0
    & \champion{59.5}
    & \dimmed{64.3}
    & \dimmed{67.5}
    & 24.6
    & \groupbest{30.8}
    & \groupbest{50.5}
    & 34.7
    & 22.5
    & 40.1
    & 50.4 \\
    MBPP (DE)
    & \champion{73.8}
    & 55.7
    & 62.1
    & 72.7
    & \dimmed{82.1}
    & \dimmed{81.5}
    & 28.5
    & \groupbest{31.7}
    & \groupbest{60.5}
    & 41.1
    & 24.0
    & 40.1
    & 62.2 \\
    \bottomrule
  \end{tabular}
  \caption{Pre-training benchmark scores of \release{base} and small open base models in percent.
    In each row, \textbf{bold} marks the best score among the compared models and \underline{underlined} the best score within each weight class.
    \basemodel{1.1} and \basemodel{1} are larger reference models, greyed out and not marked.
    The \score{Average} and \score{Overall} rows are defined in \cref{sec:pre-training-evaluation}.
  }
  \label{tab:pre-training-evals}
\end{table}

\begin{table}[!tbp]
  \centering
  \scriptsize
  \setlength{\tabcolsep}{3pt}
  \setlength{\aboverulesep}{0pt}
  \setlength{\belowrulesep}{0pt}
  \renewcommand{\arraystretch}{1.25}
  \begin{tabular}{l!{\color{AABorder}\vrule width 0.4pt}>{\columncolor{AAScoreHighlight}}rrrr!{\color{AABorder}\vrule width 0.4pt}rr!{\color{AABorder}\vrule width 1.5pt}r!{\color{AABorder}\vrule width 0.4pt}r!{\color{AABorder}\vrule width 0.4pt}r}
    \toprule
    Type
    & \multicolumn{6}{c!{\color{AABorder}\vrule width 1.5pt}}{\acs{MoE}}
    & \multicolumn{3}{c}{Dense} \\
    Active Parameters
    & \multicolumn{4}{c!{\color{AABorder}\vrule width 0.4pt}}{0.6--1B}
    & \multicolumn{2}{c!{\color{AABorder}\vrule width 1.5pt}}{\dimmed{3--4B}}
    & \multicolumn{1}{c!{\color{AABorder}\vrule width 0.4pt}}{0.8--1.1B}
    & \multicolumn{1}{c!{\color{AABorder}\vrule width 0.4pt}}{1.6--2.5B}
    & \multicolumn{1}{c}{4B} \\
    \cmidrule(lr){2-5} \cmidrule(lr){6-7} \cmidrule(lr){8-8} \cmidrule(lr){9-9} \cmidrule(lr){10-10}
    & \rotatebox{90}{\release{base}\hspace{3pt}}
    & \rotatebox{90}{Marco-Nano\hspace{3pt}}
    & \rotatebox{90}{Marco-Mini\hspace{3pt}}
    & \rotatebox{90}{Granite 4.0-H-Tiny\hspace{3pt}}
    & \dimmed{\rotatebox{90}{\basemodel{1.1}\hspace{3pt}}}
    & \dimmed{\rotatebox{90}{\basemodel{1}\hspace{3pt}}}
    & \rotatebox{90}{Qwen3.5 0.8B\hspace{3pt}}
    & \rotatebox{90}{Qwen3.5 2B\hspace{3pt}}
    & \rotatebox{90}{Qwen3.5 4B\hspace{3pt}} \\
    \midrule
    \addlinespace[2pt]
    \rowcolor{AAScoreCategory}\bfseries RULER
    & \cellcolor{AAScoreHighlightCategory}
    &
    &
    &
    &
    &
    &
    &
    &  \\
    4k
    & \groupbest{90.8}
    & 68.6
    & 82.5
    & 83.5
    & \dimmed{87.1}
    & \dimmed{86.8}
    & 71.7
    & 87.3
    & \best{95.1} \\
    8k
    & \groupbest{87.0}
    & 50.9
    & 59.6
    & 75.7
    & \dimmed{83.0}
    & \dimmed{83.7}
    & 68.8
    & 85.6
    & \best{95.2} \\
    16k
    & \groupbest{83.0}
    & 2.7
    & 0.9
    & 65.2
    & \dimmed{83.4}
    & \dimmed{80.9}
    & 58.7
    & 79.1
    & \best{91.7} \\
    32k
    & \groupbest{78.3}
    & 0.0
    & 0.2
    & 58.6
    & \dimmed{78.3}
    & \dimmed{76.5}
    & 48.4
    & 72.1
    & \best{90.5} \\
    64k
    & \groupbest{73.1}
    & \dimmed{–}
    & \dimmed{–}
    & 57.8
    & \dimmed{75.3}
    & \dimmed{72.3}
    & 57.0
    & 65.6
    & \best{80.1} \\
    128k
    & \groupbest{72.6}
    & \dimmed{–}
    & \dimmed{–}
    & 50.3
    & \dimmed{70.9}
    & \dimmed{67.9}
    & 52.0
    & 62.8
    & \best{73.3} \\
    256k
    & \groupbest{67.5}
    & \dimmed{–}
    & \dimmed{–}
    & \dimmed{–}
    & \dimmed{67.4}
    & \dimmed{69.7}
    & 45.7
    & 54.9
    & \best{69.1} \\
    512k
    & \champion{63.0}
    & \dimmed{–}
    & \dimmed{–}
    & \dimmed{–}
    & \dimmed{63.7}
    & \dimmed{65.2}
    & 44.3
    & 48.8
    & 61.7 \\
    1M
    & \champion{55.6}
    & \dimmed{–}
    & \dimmed{–}
    & \dimmed{–}
    & \dimmed{61.5}
    & \dimmed{63.2}
    & 36.3
    & 47.9
    & 54.3 \\
    \bottomrule
  \end{tabular}
  \caption{RULER scores in percent of the base models.
    Each row is the mean of the \ac*{NIAH}, \ac*{VT}, \ac*{WE} and \ac*{QA} tasks.
    Columns and marks follow \cref{tab:pre-training-evals}. `--' marks a length beyond the model's context window (\cref{app:missing-scores}).
    Larger reference models are greyed out.
  }
  \label{tab:long-context-evals}
\end{table}

\subsection{Pre-Training Evaluation}
\label{sec:pre-training-evaluation}
\paragraph{Benchmarks}
We evaluate \release{base} on the pre-training benchmark suite of the \model{1} technical report and additionally on RULER~\parencite{hsieh2024ruler} at input lengths from \num{4}k to \num{1}M tokens (\cref{tab:pre-training-benchmarks}).
The multiple-choice benchmarks score the answer choice with the highest normalised log-likelihood.
The generative benchmarks sample with at most \num{1024} new tokens and with temperature \num{0.6} and top-p \num{0.6}, unless a model's publisher recommends other sampling values.
Only Gemma 4 E2B and MiniCPM5 2B do, with temperature \num{1.0} and top-p \num{0.95}.
For both, \cref{tab:pre-training-evals} reports the scores with the recommended values.
With our sampling values, both models reach a higher \score{Overall} score (\cref{tab:pre-training-own-protocol}), but neither reaches that of \release{base}.
RULER decodes greedily with at most \num{256} new tokens.
\Cref{app:pre-training-benchmarks} details the prompting, sampling and long-context serving of all models.

\paragraph{Aggregates}
A category's \score{Average} is the mean of its benchmarks in one language.
\score{Overall} (EN) and \score{Overall} (DE) are the means of the General Knowledge, Math and Code averages of their language, so that each category counts equally.
\score{Overall} is the mean of \score{Overall} (EN) and \score{Overall} (DE).

\paragraph{Baseline Models}
We compare \release{base} with open base models with a similar number of active parameters, grouped into four weight classes: \ac{MoE} models with \numrange{0.6}{1}B and dense models with \numrange{0.8}{1.1}B, \numrange{1.6}{2.5}B and \num{4}B active parameters.
We additionally report \basemodel{1.1} and \basemodel{1} as references.
As both activate about five times as many parameters per token as \release{base}, they enter no comparison or ranking.
\Cref{tab:baseline-models} in \cref{app:baselines} lists these models.

\paragraph{Results}
\Cref{tab:pre-training-evals} reports individual benchmark scores and their aggregates for all models.
\release{base} has the highest \score{Overall} score of all compared base models, in both English and German, followed by Marco-Mini Base and Qwen3.5 4B Base.
\release{base}'s \score{Overall} performance is driven by strong performance on the Math and Code aggregates.
It features the highest Math average in both languages, as well as the best German Code average.
In General Knowledge, Marco-Mini Base and Qwen3.5 4B Base score higher than \release{base} in both languages.
In Code, \release{base} and Granite 4.0-H-Tiny Base lead, with Granite 4.0-H-Tiny Base ahead in English.
\release{base} trails \basemodel{1.1}, which activates about five times as many parameters per token, by \num{8.7} points of \score{Overall}, with drops of \qtyrange{1}{15}{\pp} across benchmarks.

\Cref{tab:long-context-evals} compares several models on RULER. While performance degrades with context size for all models, \release{base} retains \num{55.6} at \num{1}M tokens, four times the length of its longest training sequences of \num{256}k tokens.
Interestingly, Qwen3.5 4B Base scores highest among the compared models at lengths up to \num{256}k tokens, before being overtaken by \release{base} at \num{512}k and \num{1}M tokens.
\FloatBarrier

\section{Post-Training}
\label{sec:post-training}

Building on \release{base}, post-training adds instruction following, reasoning and agentic tool use capabilities, following the data mix and training recipe of \model{1.1} \parencite{alephalpha2026bienenelfe11} at a smaller scale.
Compared to \model{1} \parencite{alephalpha2026bienenelfe}, this recipe features improved agentic behaviour, geometric understanding, and token efficiency.
We start with an \ac{SFT} stage, and use the resulting \release{sft} checkpoint as the starting point of both \release{rl} and \release{opd}.
To support further research on each training stage in isolation, we release the checkpoint after each stage (\cref{fig:post-training-stages}).

\subsection{\actitle{SFT}}
\label{sec:sft}

\release{sft} is fine-tuned for \num{8000} steps on a cosine schedule with a \num{256}k-token context length.
Compared to \model{1}, it uses lower peak learning rates (\cref{tab:sft-setup} in \cref{app:sft-setup}), halves the batch size and doubles the step count, matching \model{1}'s \num{268}B total tokens.
The \ac{SFT} data mix adds spatial data, drops long-context data and shifts weight from chat and tool use towards code, maths and safety and alignment (\cref{tab:data-mixes-sft}).

\pgfplotstableread[col sep=comma, row sep=\\, format=inline]{%
  recipes,r,noise_non_agentic_min,noise_non_agentic_max,aime_unfinished_n,aime_unfinished_proxy,aime_unfinished_target,aime_raw_r,aime_finished_r,aime_finished_rho,pair_non_agentic_all,pair_non_agentic_n,pair_agentic_all,pair_agentic_n\\%
  18,0.61,2.0,4.2,12,30.5,6.8,0.54,0.76,0.82,72.0,493,53.2,158\\%
}\sftsummary
\pgfplotstablegetelem{0}{recipes}\of\sftsummary\let\sftrecipes\pgfplotsretval
\pgfplotstablegetelem{0}{r}\of\sftsummary\let\sftpooledr\pgfplotsretval
\pgfplotstablegetelem{0}{noise_non_agentic_min}\of\sftsummary\let\sftnoisemin\pgfplotsretval
\pgfplotstablegetelem{0}{noise_non_agentic_max}\of\sftsummary\let\sftnoisemax\pgfplotsretval
\pgfplotstablegetelem{0}{aime_unfinished_n}\of\sftsummary\let\sftaimeunfn\pgfplotsretval
\pgfplotstablegetelem{0}{aime_unfinished_proxy}\of\sftsummary\let\sftaimeunfproxy\pgfplotsretval
\pgfplotstablegetelem{0}{aime_unfinished_target}\of\sftsummary\let\sftaimeunftarget\pgfplotsretval
\pgfplotstablegetelem{0}{aime_raw_r}\of\sftsummary\let\sftaimerawr\pgfplotsretval
\pgfplotstablegetelem{0}{aime_finished_r}\of\sftsummary\let\sftaimefinr\pgfplotsretval
\pgfplotstablegetelem{0}{aime_finished_rho}\of\sftsummary\let\sftaimefinrho\pgfplotsretval
\pgfplotstablegetelem{0}{pair_non_agentic_all}\of\sftsummary\let\sftpairnaall\pgfplotsretval
\pgfplotstablegetelem{0}{pair_non_agentic_n}\of\sftsummary\let\sftpairnan\pgfplotsretval
\pgfplotstablegetelem{0}{pair_agentic_all}\of\sftsummary\let\sftpairagall\pgfplotsretval
\pgfplotstablegetelem{0}{pair_agentic_n}\of\sftsummary\let\sftpairagn\pgfplotsretval

\begin{figure}[t]
  \centering
  \pgfplotstableread[col sep=comma, row sep=\\, format=inline]{%
    recipes\\%
    18\\%
  }\sftsummary
  \pgfplotstablegetelem{0}{recipes}\of\sftsummary\let\sftrecipes\pgfplotsretval

  \includegraphics{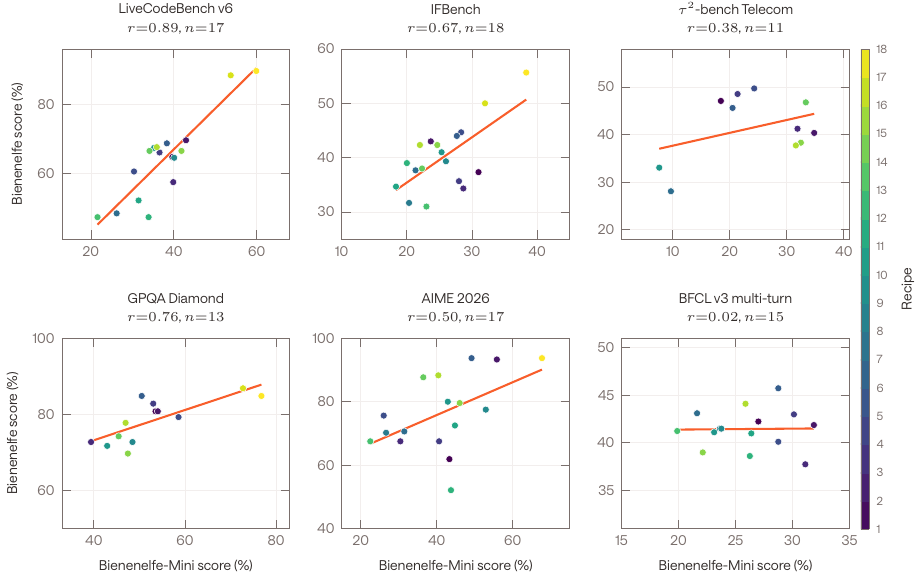}
  \caption{\model{} score against \model{mini} score of the \acs*{SFT} checkpoints of \num{\sftrecipes} data recipes.
    Each panel denotes a benchmark, and each point is one recipe, which has the same colour in every panel.
    The line is the least-squares fit of the \model{} score on the \model{mini} score.
    Each panel gives the Pearson correlation \(r\) and the number of recipes \(n\) scored on its benchmark.
  }
  \label{fig:sft-ablations}
\end{figure}

\paragraph{Case Study: Predicting Recipe Scores}
We used \model{mini} as a proxy to iterate on and select the \ac{SFT} data mix for larger \model{} models.
During development, we ran \num{18} recipes with both \model{mini} and either \model{1} or \model{1.1}.
These recipes cover merge-mix domain weightings, dataset filtering, targeted upsampling, an agentic specialist mix and several other variations in training.
By comparing benchmark results after training, we can test whether proxy-scale runs predict target-scale performance.
\Cref{fig:sft-ablations} plots the \model{} score against the \model{mini} score per recipe and adds a least-squares fit.

The \model{mini} score of a recipe correlates with its respective \model{1} or \model{1.1} score on the knowledge, math, code and instruction-following benchmarks.
Across all benchmarks, the Pearson correlation of the two scores is \(r {=} \num{\sftpooledr}\) after centring both on the mean of their benchmark.
\Cref{app:sft-ablations} finds that \model{mini} accurately predicts recipe rankings for the other \model{} models on these non-agentic benchmarks.
Across the four non-agentic benchmarks, the single-run \ac{SFT} noise is \qtyrange{\sftnoisemin}{\sftnoisemax}{\pp} on both models, well below the spread across recipes.
\Cref{fig:sft-pairwise-agreement} shows that the share of recipe pairs that both models order the same way increases from chance below the noise floor to over \qty{90}{\percent} when two recipes differ by at least \qty{10}{\pp} on \model{mini}.
Conversely, \model{mini} correlates weakly with the larger \model{} models on the agentic benchmarks \ac{BFCL} v3 multi-turn and \taubench{2} Telecom.
This trend is also shown in \cref{fig:sft-pairwise-agreement}, where this share stays roughly at chance for agentic benchmarks.
We therefore ablate agentic recipes directly on the larger \model{} models with a bespoke \num{16.8}B-token \ac{SFT} run (\num{1000} steps, quarter batch; \qty{6}{\percent} of full \ac{SFT}).

AIME 2026 correlates less than the other non-agentic benchmarks.
Investigating this trend across \num{\sftaimeunfn} recipes, we find that an average of \qty{\sftaimeunfproxy}{\percent} of \model{mini} responses are cut off early, mostly because of looping in the reasoning.
In contrast, only \qty{\sftaimeunftarget}{\percent} of responses are cut off for the larger models.
Since the cut-off rate of \model{mini} does not predict that of the larger models, it adds scale-specific noise to the comparison.
For these \num{\sftaimeunfn} recipes, normalising \model{mini}'s accuracy by its share of finished responses raises the AIME 2026 correlation with both \model{} models from \(r {=} \num{\sftaimerawr}\) to \(r {=} \num{\sftaimefinr}\) (\(\rho {=} \num{\sftaimefinrho}\)).

\FloatBarrier

\subsection{\actitle{RL}}
\label{sec:rl}
\ac{RL} training of \model{mini} runs for \num{2000} steps with a batch size of \num{256} groups of size \num{8}, a maximum sequence length of \num{128}k tokens and a completion limit of \num{65536} tokens.
It follows an updated version of the \ac{RL} setup of \model{1.1} otherwise.
Compared with \model{1}, the environment mix moves weight from short-form reasoning to long-horizon agentic tasks and especially terminal use.
\Cref{tab:data-mixes-rl} in \cref{app:data-mixes} details the composition of the environment mix.
In addition, we introduce a reward for abstention behaviour in closed-book question answering environments (cf.\ \cref{app:rl-abstention}).

\paragraph{Case Study: Thinking Efficiency}
\model{mini} served as a cheap proxy to iterate on features and environments for \model{1.1}, most notably its thinking efficiency.
For a prompt sampled at reasoning effort \(e\), let \(r_i \in [0, 1]\) be the environment reward of rollout \(i\) in its group, \(\ell_i\) the number of tokens the policy generates for this rollout, and \(\tilde{\ell}\) the median of \(\ell_i\) over the rollouts with \(r_i {>} 0\).
A solved rollout is now penalised based on a factor
\begin{equation}
  f_i = 1 - \operatorname{clip}\left(\frac{w_e(p)}{a_e} \log_2 \frac{\ell_i}{(1 + \sigma a_e) \, \tilde{\ell}}, 0, 1\right),
  \qquad
  w_e(p) = \operatorname{clip}\left(\frac{p - p_e}{1 - p_e}, 0, 1\right),
  \qquad
  p = \operatorname{mean}_j r_j.
  \label{eq:length-penalty}
\end{equation}
The weight \(w_e\) gates the penalty based on the group's mean reward so as not to impact extrapolation for hard prompts.
To incentivise different reasoning lengths across effort levels, we set its \(p_e\) to \num{0.75}, \num{0.5}, \num{0.25} and \num{0} for \texttt{high}, \texttt{medium}, \texttt{low} and \texttt{none}.
The window \(a_e {=} 2^{-k}\) similarly uses \(k {=} 0, 1, 2, 3\) for \texttt{high}, \texttt{medium}, \texttt{low} and \texttt{none} to tie the penalty's weight and its slack \(\sigma {=} \num{0.5}\) to the effort mode.
The factor does not multiply the reward directly.
It is instead rescaled to \([0.5, 1]\) and combined with the other format rewards into one multiplier by the \(p\)-norm aggregation of \model{1} \parencite{alephalpha2026bienenelfe}, which is itself bounded below by \num{0.5}.
The length penalty alone thus removes at most a quarter of a solved rollout's reward.
In comparison to, e.g., MiMo-V2.6 \parencite{xiaomi2026mimov26}, our penalty depends on the reasoning effort, scales the reward multiplicatively and scales with the group's mean reward.
We individually and jointly validated all of these decisions on \model{mini} experiments before applying \cref{eq:length-penalty} to \model{1.1}, where it contributes to \qty{41}{\percent} fewer output tokens per task in average than \model{1}.
However, the output length of \model{1.1} differs more between the \texttt{low} and \texttt{high} reasoning efforts than that of \model{mini}.
In particular, during \ac{RL}, the ratio of the mean output length at \texttt{high} effort to that at \texttt{low} effort grows more for \model{1.1} than for \model{mini} (\cref{fig:effort-separation} in \cref{app:rl-ablations}), likely due to the higher model capacity of \model{1.1}.
Experiments on other behaviours, such as language consistency, show the same pattern, with \model{mini} generally mirroring the training dynamics of larger models, while failing to capture complex behaviours that only appear at scale.

\subsection{\actitle{OPD} from \texorpdfstring{\model{1.1}}{Bienenelfe 1.1}}
\label{sec:opd}

\release{opd} adds an \ac{OPD} objective \parencite{agarwal2024policy} to the \ac{RL} run of \cref{sec:rl}, keeping it otherwise identical.
It uses \model{1.1} as the teacher, which scores a random rollout per group for all environments that were also included in \model{1.1} training.
The policy \(\pi_\theta\) minimises the token-level reverse \ac{KL} divergence to the frozen teacher \(\pi_{\mathrm{T}}\), yielding the loss
\begin{equation}
  \mathcal{L} = \mathcal{L}_{\mathrm{RL}} + \frac{\lambda}{Z} \sum_t 2^{-K_{<t}/H} \, \mathrm{KL}(\pi_\theta(\cdot \mid s_t) \,\|\, \pi_{\mathrm{T}}(\cdot \mid s_t)),
  \label{eq:opd}
\end{equation}
where \(s_t\) is the context before token \(t\), and \(Z\) the token count that normalises the \ac{RL} loss.
\(K_{<t}\) is the \ac{KL} divergence summed over the episode's tokens before \(t\), in nats, so a token's weight halves for every \(H {=} \num{1024}\) nats the policy has already drifted from the teacher.
We set the \ac{OPD} weight \(\lambda {=} \num{0.05}\).
The \ac{KL} divergence covers the sampled token, the teacher's \num{127} most likely other tokens and one bucket for the remaining probability mass, which bounds the divergence over the full vocabulary from below.

\begin{figure}[t]
  \centering
  \includegraphics{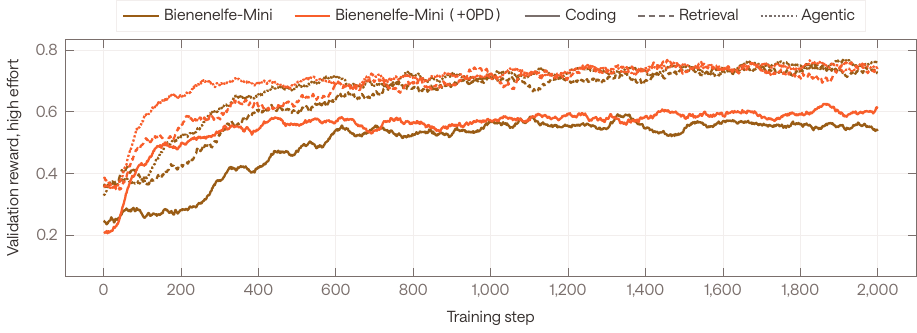}
  \caption{ Validation reward at high reasoning effort during \acs*{RL} with and without \acs*{OPD} from \model{1.1}, per environment group.
    Agentic covers tool use and customer-service conversations, retrieval covers search, and coding covers code, software engineering and terminal use.
    Math, instruction following and the remaining environments are in none of the groups.
    Each group averages its environments with equal weight, and lines are centred moving averages over \num{51} steps.
    On coding, the run without \acs*{OPD} drops furthest early in training on the two Terminus~2 harnesses (\cref{sec:opd}).
  }
  \label{fig:rl-validation}
\end{figure}

\Cref{fig:rl-validation} shows the validation reward of \ac{RL} with and without \ac{OPD} for agentic, retrieval and coding environments.
With \ac{OPD} from \model{1.1}, all three groups improve much faster early in training.
\ac{RL} alone catches up on agentic and retrieval environments by step \num{1000}.
On coding, it stays a few points behind to the end of training.
The agentic coding environments run each task in one of several agent harnesses.
Two of them, the Terminus~2 harnesses, offer no tool calls and expect every reply as one JSON or XML document of keystrokes.
Without \ac{OPD}, the validation reward on these two harnesses stays between \num{0.13} and \num{0.21} from step \num{100} to step \num{300} and recovers to \num{0.54} over the last \num{250} steps, against \num{0.65} and \num{0.67} with \ac{OPD}.
On the four tool-calling harnesses, it is \numrange{0.51}{0.57} over the last \num{250} steps without \ac{OPD} against \numrange{0.55}{0.63} with it.
\Cref{fig:rl-checkpoint-evals} in \cref{app:rl-checkpoint-evals} shows the same trend for the benchmark scores of the intermediate checkpoints.
The checkpoints with \ac{OPD} score higher early in training, but this difference vanishes by step \num{2000}, where the two runs are within \num{0.2} points on \score{Overall} (\cref{sec:post-training-evaluation}).
We thus find that \ac{OPD} speeds up early training and keeps the policy stable where \ac{RL} alone drops at first, which is in line with recent reports that \ac{OPD} combines well with \ac{RL} \parencite{xiaomi2026mimov2flash}.

\begin{table}[p]
  \centering
  \scriptsize
  \setlength{\tabcolsep}{2.5pt}
  \setlength{\aboverulesep}{0pt}
  \setlength{\belowrulesep}{0pt}
  \renewcommand{\arraystretch}{1.05}
  \begin{tabularx}{\dimexpr\linewidth-4pt\relax}{>{\raggedright\arraybackslash}X!{\color{AABorder}\vrule width 0.4pt}>{\columncolor{AAScoreHighlight}}rrrrrr!{\color{AABorder}\vrule width 0.4pt}r!{\color{AABorder}\vrule width 0.4pt}rrr!{\color{AABorder}\vrule width 1.5pt}rr!{\color{AABorder}\vrule width 0.4pt}rrrr!{\color{AABorder}\vrule width 0.4pt}r}
    \toprule
    Type
    & \multicolumn{10}{c!{\color{AABorder}\vrule width 1.5pt}}{\acs{MoE}}
    & \multicolumn{7}{c}{Dense} \\
    Active Parameters
    & \multicolumn{6}{c!{\color{AABorder}\vrule width 0.4pt}}{0.6--1B}
    & \multicolumn{1}{c!{\color{AABorder}\vrule width 0.4pt}}{\dimmed{1.5B}}
    & \multicolumn{3}{c!{\color{AABorder}\vrule width 1.5pt}}{\dimmed{3--4B}}
    & \multicolumn{2}{c!{\color{AABorder}\vrule width 0.4pt}}{0.8--1.1B}
    & \multicolumn{4}{c!{\color{AABorder}\vrule width 0.4pt}}{1.6--2.5B}
    & \multicolumn{1}{c}{4B} \\
    \cmidrule(lr){2-7} \cmidrule(lr){8-8} \cmidrule(lr){9-11} \cmidrule(lr){12-13} \cmidrule(lr){14-17} \cmidrule(lr){18-18}
    & \rotatebox{90}{\release{rl}\hspace{3pt}}
    & \dimmed{\rotatebox{90}{\release{opd}\hspace{3pt}}}
    & \dimmed{\rotatebox{90}{\release{sft}\hspace{3pt}}}
    & \rotatebox{90}{Marco-Nano\hspace{3pt}}
    & \rotatebox{90}{Marco-Mini\hspace{3pt}}
    & \rotatebox{90}{Granite 4.0-H-Tiny\hspace{3pt}}
    & \dimmed{\rotatebox{90}{LFM2.5-8B-A1B\textsuperscript{\ddag}\hspace{3pt}}}
    & \dimmed{\rotatebox{90}{Inkling 2 Mini\hspace{3pt}}}
    & \dimmed{\rotatebox{90}{\model{1.1}\hspace{3pt}}}
    & \dimmed{\rotatebox{90}{\model{1}\hspace{3pt}}}
    & \rotatebox{90}{Qwen3.5 0.8B\hspace{3pt}}
    & \rotatebox{90}{MiniCPM5 1B\hspace{3pt}}
    & \rotatebox{90}{Granite 4.0 1B\hspace{3pt}}
    & \rotatebox{90}{Qwen3.5 2B\hspace{3pt}}
    & \rotatebox{90}{Gemma 4 E2B\hspace{3pt}}
    & \rotatebox{90}{MiniCPM5 2B\hspace{3pt}}
    & \rotatebox{90}{Qwen3.5 4B\hspace{3pt}} \\
    \midrule
    \addlinespace[2pt]
    \rowcolor{AAScoreOverall}\textit{Overall}
    & \cellcolor{AAScoreHighlightOverall}\avg{\champion{65.5}}
    & \avg{\dimmed{65.3}}
    & \avg{\dimmed{51.6}}
    & \avg{19.1}
    & \avg{27.5}
    & \avg{27.8}
    & \avg{\dimmed{–}}
    & \avg{\dimmed{77.5}}
    & \avg{\dimmed{75.6}}
    & \avg{\dimmed{69.5}}
    & \avg{13.2}
    & \avg{\groupbest{18.3}}
    & \avg{21.8}
    & \avg{39.0}
    & \avg{39.8}
    & \avg{\groupbest{57.7}}
    & \avg{59.4} \\
    \rowcolor{AAScoreOverall}\textit{Overall (EN)}
    & \cellcolor{AAScoreHighlightOverall}\avg{\champion{63.0}}
    & \avg{\dimmed{63.7}}
    & \avg{\dimmed{51.9}}
    & \avg{17.6}
    & \avg{23.4}
    & \avg{25.5}
    & \avg{\dimmed{–}}
    & \avg{\dimmed{75.1}}
    & \avg{\dimmed{73.6}}
    & \avg{\dimmed{65.7}}
    & \avg{16.5}
    & \avg{\groupbest{24.0}}
    & \avg{22.7}
    & \avg{36.9}
    & \avg{37.7}
    & \avg{\groupbest{58.5}}
    & \avg{60.1} \\
    \rowcolor{AAScoreOverall}\textit{Overall (DE)}
    & \cellcolor{AAScoreHighlightOverall}\avg{\champion{68.0}}
    & \avg{\dimmed{66.9}}
    & \avg{\dimmed{51.3}}
    & \avg{20.6}
    & \avg{31.5}
    & \avg{30.1}
    & \avg{\dimmed{–}}
    & \avg{\dimmed{79.9}}
    & \avg{\dimmed{77.6}}
    & \avg{\dimmed{73.3}}
    & \avg{9.9}
    & \avg{\groupbest{12.5}}
    & \avg{20.9}
    & \avg{41.0}
    & \avg{41.9}
    & \avg{\groupbest{56.9}}
    & \avg{58.7} \\
    \midrule
    \rowcolor{AAScoreCategory}\bfseries Knowledge
    & \cellcolor{AAScoreHighlightCategory}
    &
    &
    &
    &
    &
    &
    &
    &
    &
    &
    &
    &
    &
    &
    &
    &  \\
    \textit{Average (EN)}
    & \avg{\groupbest{31.0}}
    & \avg{\dimmed{32.5}}
    & \avg{\dimmed{30.0}}
    & \avg{12.0}
    & \avg{24.7}
    & \avg{16.5}
    & \avg{\dimmed{–}}
    & \avg{\dimmed{41.4}}
    & \avg{\dimmed{38.6}}
    & \avg{\dimmed{35.4}}
    & \avg{10.2}
    & \avg{\groupbest{10.9}}
    & \avg{15.1}
    & \avg{21.5}
    & \avg{17.7}
    & \avg{\groupbest{27.7}}
    & \avg{\best{32.2}} \\
    \textit{Average (DE)}
    & \avg{\groupbest{40.6}}
    & \avg{\dimmed{39.8}}
    & \avg{\dimmed{27.8}}
    & \avg{6.3}
    & \avg{27.0}
    & \avg{18.3}
    & \avg{\dimmed{–}}
    & \avg{\dimmed{60.8}}
    & \avg{\dimmed{52.9}}
    & \avg{\dimmed{48.7}}
    & \avg{\groupbest{8.8}}
    & \avg{7.8}
    & \avg{12.1}
    & \avg{28.4}
    & \avg{22.2}
    & \avg{\groupbest{30.3}}
    & \avg{\best{41.9}} \\
    GPQA Diamond (EN)
    & \groupbest{73.9}
    & \dimmed{78.0}
    & \dimmed{73.7}
    & 23.2
    & 58.1
    & 33.3
    & \dimmed{–}
    & \dimmed{87.2}
    & \dimmed{88.1}
    & \dimmed{85.6}
    & \groupbest{27.8}
    & 25.1
    & 34.1
    & 55.6
    & 39.6
    & \groupbest{67.1}
    & \best{78.0} \\
    GPQA Diamond (DE)
    & \groupbest{70.1}
    & \dimmed{68.6}
    & \dimmed{50.1}
    & 8.9
    & 49.3
    & 30.3
    & \dimmed{–}
    & \dimmed{87.7}
    & \dimmed{83.7}
    & \dimmed{81.9}
    & \groupbest{12.8}
    & 11.5
    & 17.5
    & 51.3
    & 39.1
    & \groupbest{52.7}
    & \best{74.3} \\
    Humanity's Last Exam Diamond (EN)
    & \groupbest{5.4}
    & \dimmed{5.9}
    & \dimmed{6.6}
    & 3.6
    & 4.0
    & 4.7
    & \dimmed{–}
    & \dimmed{14.5}
    & \dimmed{10.5}
    & \dimmed{6.5}
    & 0.0
    & \groupbest{5.8}
    & 5.9
    & 0.8
    & 4.3
    & \champion{6.5}
    & 3.4 \\
    Humanity's Last Exam (DE)
    & \champion{11.1}
    & \dimmed{10.9}
    & \dimmed{5.5}
    & 3.7
    & 4.8
    & 6.2
    & \dimmed{–}
    & \dimmed{33.9}
    & \dimmed{22.1}
    & \dimmed{15.4}
    & \groupbest{4.8}
    & 4.1
    & 6.7
    & 5.4
    & 5.2
    & \groupbest{7.9}
    & 9.5 \\
    AA-Omniscience Accuracy\textsuperscript{\dag}
    & \groupbest{13.8}
    & \dimmed{13.7}
    & \dimmed{9.7}
    & 9.2
    & 12.0
    & 11.7
    & \dimmed{8.7}
    & \dimmed{22.5}
    & \dimmed{17.3}
    & \dimmed{14.2}
    & \groupbest{2.8}
    & 1.7
    & 5.2
    & 8.2
    & 9.2
    & \groupbest{9.5}
    & \best{15.2} \\
    \leavevmode\dimmed{AA-Omniscience Index\textsuperscript{\dag}}
    & \dimmed{\groupbest{-18.0}}
    & \dimmed{-26.7}
    & \dimmed{-34.7}
    & \dimmed{-79.0}
    & \dimmed{-71.8}
    & \dimmed{-73.0}
    & \dimmed{-24.7}
    & \dimmed{1.7}
    & \dimmed{-14.8}
    & \dimmed{-35.5}
    & \dimmed{-92.7}
    & \dimmed{\groupbest{-12.8}}
    & \dimmed{-83.5}
    & \dimmed{-77.5}
    & \dimmed{-23.8}
    & \dimmed{\champion{-12.2}}
    & \dimmed{-62.0} \\
    \midrule
    \rowcolor{AAScoreCategory}\bfseries Math
    & \cellcolor{AAScoreHighlightCategory}
    &
    &
    &
    &
    &
    &
    &
    &
    &
    &
    &
    &
    &
    &
    &
    &  \\
    \textit{Average (EN)}
    & \avg{\champion{63.0}}
    & \avg{\dimmed{66.1}}
    & \avg{\dimmed{48.7}}
    & \avg{8.5}
    & \avg{25.4}
    & \avg{3.5}
    & \avg{\dimmed{–}}
    & \avg{\dimmed{80.3}}
    & \avg{\dimmed{77.4}}
    & \avg{\dimmed{70.5}}
    & \avg{1.7}
    & \avg{\groupbest{23.4}}
    & \avg{1.4}
    & \avg{21.8}
    & \avg{23.1}
    & \avg{\groupbest{60.2}}
    & \avg{60.9} \\
    \textit{Average (DE)}
    & \avg{\champion{76.6}}
    & \avg{\dimmed{74.6}}
    & \avg{\dimmed{38.1}}
    & \avg{6.8}
    & \avg{23.1}
    & \avg{3.2}
    & \avg{\dimmed{–}}
    & \avg{\dimmed{97.8}}
    & \avg{\dimmed{94.6}}
    & \avg{\dimmed{89.7}}
    & \avg{1.2}
    & \avg{\groupbest{2.4}}
    & \avg{1.8}
    & \avg{33.9}
    & \avg{26.0}
    & \avg{\groupbest{70.6}}
    & \avg{61.0} \\
    AIME 2025 (EN)
    & \champion{82.1}
    & \dimmed{82.9}
    & \dimmed{65.4}
    & 12.3
    & 32.5
    & 6.7
    & \dimmed{42.5}
    & \dimmed{98.5}
    & \dimmed{98.3}
    & \dimmed{95.6}
    & 0.2
    & \groupbest{38.5}
    & 3.1
    & 29.4
    & 30.0
    & \groupbest{81.2}
    & 79.6 \\
    AIME 2025 (DE)
    & \champion{72.3}
    & \dimmed{72.3}
    & \dimmed{39.4}
    & 6.7
    & 21.7
    & 3.3
    & \dimmed{–}
    & \dimmed{97.9}
    & \dimmed{95.2}
    & \dimmed{88.5}
    & 2.1
    & \groupbest{3.8}
    & 3.3
    & 31.0
    & 24.2
    & \groupbest{66.7}
    & 57.5 \\
    AIME 2026 (EN)
    & \groupbest{86.9}
    & \dimmed{87.9}
    & \dimmed{71.5}
    & 20.2
    & 46.5
    & 2.9
    & \dimmed{50.0}
    & \dimmed{97.1}
    & \dimmed{95.8}
    & \dimmed{95.6}
    & 0.2
    & \groupbest{38.3}
    & 1.7
    & 29.8
    & 40.2
    & \champion{88.5}
    & 83.5 \\
    AIME 2026 (DE)
    & \champion{80.8}
    & \dimmed{76.9}
    & \dimmed{36.9}
    & 6.9
    & 24.6
    & 3.1
    & \dimmed{–}
    & \dimmed{97.7}
    & \dimmed{94.0}
    & \dimmed{90.8}
    & 0.4
    & \groupbest{1.0}
    & 0.2
    & 36.7
    & 27.9
    & \groupbest{74.6}
    & 64.6 \\
    BeyondAIME
    & \champion{62.6}
    & \dimmed{68.4}
    & \dimmed{53.4}
    & 1.6
    & 20.1
    & 3.0
    & \dimmed{–}
    & \dimmed{79.1}
    & \dimmed{83.8}
    & \dimmed{81.1}
    & 0.0
    & \groupbest{16.8}
    & 0.1
    & 13.6
    & 19.6
    & \groupbest{59.3}
    & 57.4 \\
    miniF2F
    & \groupbest{20.3}
    & \dimmed{25.4}
    & \dimmed{4.7}
    & 0.0
    & 2.5
    & 1.4
    & \dimmed{–}
    & \dimmed{46.3}
    & \dimmed{31.5}
    & \dimmed{9.5}
    & \groupbest{6.5}
    & 0.0
    & 0.7
    & \groupbest{14.2}
    & 2.6
    & 11.6
    & \best{23.1} \\
    \midrule
    \rowcolor{AAScoreCategory}\bfseries Agentic
    & \cellcolor{AAScoreHighlightCategory}
    &
    &
    &
    &
    &
    &
    &
    &
    &
    &
    &
    &
    &
    &
    &
    &  \\
    \textit{Average (EN)}
    & \avg{\groupbest{46.9}}
    & \avg{\dimmed{50.0}}
    & \avg{\dimmed{27.9}}
    & \avg{10.2}
    & \avg{10.1}
    & \avg{16.0}
    & \avg{\dimmed{–}}
    & \avg{\dimmed{65.9}}
    & \avg{\dimmed{59.6}}
    & \avg{\dimmed{57.5}}
    & \avg{24.1}
    & \avg{\groupbest{28.2}}
    & \avg{15.6}
    & \avg{38.2}
    & \avg{18.2}
    & \avg{\champion{54.1}}
    & \avg{50.5} \\
    \taubench{2} (Telecom)
    & \groupbest{82.5}
    & \dimmed{96.2}
    & \dimmed{23.1}
    & 7.9
    & 6.1
    & 19.6
    & \dimmed{88.1}
    & \dimmed{79.8}
    & \dimmed{93.0}
    & \dimmed{93.9}
    & 50.6
    & \groupbest{89.8}
    & 24.3
    & 83.0
    & 19.9
    & \champion{98.8}
    & 98.0 \\
    \taubench{2} (Retail)
    & \groupbest{64.6}
    & \dimmed{66.7}
    & \dimmed{50.6}
    & 5.3
    & 5.6
    & 24.9
    & \dimmed{39.8}
    & \dimmed{72.2}
    & \dimmed{70.8}
    & \dimmed{70.8}
    & \groupbest{36.3}
    & 31.6
    & 29.8
    & 58.8
    & 24.0
    & \champion{67.5}
    & 63.2 \\
    \taubench{2} (Airline)
    & \groupbest{63.3}
    & \dimmed{66.7}
    & \dimmed{45.3}
    & 45.3
    & 46.7
    & 28.7
    & \dimmed{–}
    & \dimmed{81.3}
    & \dimmed{76.0}
    & \dimmed{75.3}
    & 48.7
    & \groupbest{50.7}
    & 20.7
    & 61.3
    & 34.0
    & \groupbest{74.0}
    & \best{79.3} \\
    \taubench{3} (Banking)
    & \groupbest{20.9}
    & \dimmed{24.7}
    & \dimmed{4.4}
    & 0.5
    & 0.0
    & 2.1
    & \dimmed{–}
    & \dimmed{42.8}
    & \dimmed{28.6}
    & \dimmed{38.7}
    & \groupbest{2.1}
    & 1.3
    & 1.3
    & 3.4
    & 3.4
    & \champion{22.2}
    & 7.0 \\
    BrowseComp
    & \groupbest{20.0}
    & \dimmed{21.2}
    & \dimmed{15.6}
    & 0.1
    & 0.5
    & 1.6
    & \dimmed{–}
    & \dimmed{60.4}
    & \dimmed{34.8}
    & \dimmed{31.9}
    & \groupbest{3.9}
    & 0.2
    & 1.5
    & 13.7
    & 3.6
    & \champion{36.9}
    & 27.3 \\
    BFCL v4 (Overall)
    & \groupbest{59.0}
    & \dimmed{57.5}
    & \dimmed{47.2}
    & 11.7
    & 11.8
    & 35.4
    & \dimmed{49.7}
    & \dimmed{61.7}
    & \dimmed{62.7}
    & \dimmed{60.0}
    & \groupbest{27.0}
    & 24.1
    & 31.8
    & 45.1
    & 40.5
    & \champion{68.5}
    & 63.9 \\
    TerminalBench 2.1
    & \champion{18.0}
    & \dimmed{16.9}
    & \dimmed{9.4}
    & 0.7
    & 0.4
    & 0.0
    & \dimmed{–}
    & \dimmed{62.9}
    & \dimmed{51.3}
    & \dimmed{31.8}
    & \groupbest{0.0}
    & \groupbest{0.0}
    & 0.0
    & 1.9
    & 1.9
    & \groupbest{10.9}
    & 15.0 \\
    \midrule
    \rowcolor{AAScoreCategory}\bfseries Code
    & \cellcolor{AAScoreHighlightCategory}
    &
    &
    &
    &
    &
    &
    &
    &
    &
    &
    &
    &
    &
    &
    &
    &  \\
    \textit{Average (EN)}
    & \avg{\champion{55.3}}
    & \avg{\dimmed{56.9}}
    & \avg{\dimmed{40.6}}
    & \avg{3.0}
    & \avg{7.9}
    & \avg{7.4}
    & \avg{\dimmed{–}}
    & \avg{\dimmed{68.6}}
    & \avg{\dimmed{69.5}}
    & \avg{\dimmed{63.6}}
    & \avg{1.4}
    & \avg{\groupbest{13.2}}
    & \avg{3.2}
    & \avg{12.7}
    & \avg{26.4}
    & \avg{\groupbest{51.1}}
    & \avg{41.8} \\
    LiveCodeBench v6
    & \champion{76.5}
    & \dimmed{79.9}
    & \dimmed{56.8}
    & 9.1
    & 23.6
    & 21.1
    & \dimmed{–}
    & \dimmed{86.2}
    & \dimmed{93.0}
    & \dimmed{85.4}
    & 2.8
    & \groupbest{34.5}
    & 9.1
    & 15.9
    & 48.8
    & \groupbest{72.7}
    & 41.6 \\
    SciCode (Sub-Step)
    & \champion{31.6}
    & \dimmed{33.6}
    & \dimmed{20.7}
    & *
    & *
    & *
    & \dimmed{–}
    & \dimmed{45.5}
    & \dimmed{45.1}
    & \dimmed{41.6}
    & 0.1
    & \groupbest{4.7}
    & *
    & 9.5
    & 21.1
    & \groupbest{28.0}
    & 27.0 \\
    SWE-bench Verified
    & \champion{57.8}
    & \dimmed{57.2}
    & \dimmed{44.2}
    & *
    & *
    & 1.2
    & \dimmed{–}
    & \dimmed{74.0}
    & \dimmed{70.4}
    & \dimmed{64.0}
    & \groupbest{1.2}
    & 0.4
    & 0.4
    & 12.6
    & 9.4
    & \groupbest{52.6}
    & 56.8 \\
    \midrule
    \rowcolor{AAScoreCategory}\bfseries Engineering
    & \cellcolor{AAScoreHighlightCategory}
    &
    &
    &
    &
    &
    &
    &
    &
    &
    &
    &
    &
    &
    &
    &
    &  \\
    \textit{Average (EN)}
    & \avg{\champion{75.0}}
    & \avg{\dimmed{76.5}}
    & \avg{\dimmed{69.4}}
    & \avg{8.3}
    & \avg{20.0}
    & \avg{21.8}
    & \avg{\dimmed{–}}
    & \avg{\dimmed{78.7}}
    & \avg{\dimmed{84.6}}
    & \avg{\dimmed{63.7}}
    & \avg{0.2}
    & \avg{\groupbest{15.5}}
    & \avg{16.8}
    & \avg{7.3}
    & \avg{46.0}
    & \avg{\groupbest{67.1}}
    & \avg{58.2} \\
    BenchCAD Code Edit (Text-Only)
    & \champion{74.0}
    & \dimmed{76.4}
    & \dimmed{67.8}
    & 9.5
    & 13.8
    & 27.9
    & \dimmed{–}
    & \dimmed{76.7}
    & \dimmed{86.2}
    & \dimmed{52.2}
    & 0.3
    & \groupbest{12.0}
    & 19.2
    & 11.3
    & 38.8
    & \groupbest{63.9}
    & 47.9 \\
    BenchCAD Code QA (Text-Only)
    & \champion{76.1}
    & \dimmed{76.6}
    & \dimmed{71.0}
    & 7.0
    & 26.1
    & 15.8
    & \dimmed{–}
    & \dimmed{80.6}
    & \dimmed{82.9}
    & \dimmed{75.3}
    & 0.0
    & \groupbest{19.0}
    & 14.4
    & 3.4
    & 53.2
    & \groupbest{70.3}
    & 68.5 \\
    \midrule
    \rowcolor{AAScoreCategory}\bfseries Instruction Following
    & \cellcolor{AAScoreHighlightCategory}
    &
    &
    &
    &
    &
    &
    &
    &
    &
    &
    &
    &
    &
    &
    &
    &  \\
    \textit{Average (EN)}
    & \avg{\champion{75.3}}
    & \avg{\dimmed{73.7}}
    & \avg{\dimmed{38.5}}
    & \avg{19.6}
    & \avg{28.3}
    & \avg{20.3}
    & \avg{\dimmed{–}}
    & \avg{\dimmed{76.8}}
    & \avg{\dimmed{82.7}}
    & \avg{\dimmed{78.8}}
    & \avg{6.3}
    & \avg{\groupbest{48.2}}
    & \avg{23.5}
    & \avg{33.2}
    & \avg{36.7}
    & \avg{\groupbest{63.1}}
    & \avg{56.5} \\
    IFBench (Loose-Prompt)
    & \champion{75.3}
    & \dimmed{73.7}
    & \dimmed{38.5}
    & 19.6
    & 28.3
    & 20.3
    & \dimmed{56.5}
    & \dimmed{76.8}
    & \dimmed{82.7}
    & \dimmed{78.8}
    & 6.3
    & \groupbest{48.2}
    & 23.5
    & 33.2
    & 36.7
    & \groupbest{63.1}
    & 56.5 \\
    \bottomrule
  \end{tabularx}
  \caption{Post-training benchmark scores of \release{rl}, \release{opd}, \release{sft} and open baseline models (part I of II), in percent except for the AA-Omniscience Index, which ranges from \num{-100} to \num{100}.
    In each row, \textbf{bold} marks the best score among the compared models and \underline{underlined} the best score within each weight class; bold and underline compare unrounded scores, so of two cells that print the same score, only one may be marked.
    Grey columns are reference models, which take no mark and enter no ranking.
    Grey and indented rows enter no average. `*' marks a benchmark that does not fit in the model's context window and counts as \num{0} in the averages. `--' marks a missing score, and the averages that would include it are left empty (\cref{app:missing-scores}).
    \textsuperscript{\dag} marks a score on the public subset of AA-Omniscience.
    \textsuperscript{\ddag} marks scores taken from the official model card, as the model's licence does not permit our evaluation.
    \Cref{sec:post-training-evaluation} defines the \score{Average} and \score{Overall} rows.
    The \score{Overall} rows aggregate the categories of both this table and \cref{tab:post-training-evals-2}.
  }
  \label{tab:post-training-evals}
\end{table}

\begin{table}[p]
  \centering
  \scriptsize
  \setlength{\tabcolsep}{2.5pt}
  \setlength{\aboverulesep}{0pt}
  \setlength{\belowrulesep}{0pt}
  \renewcommand{\arraystretch}{1.05}
  \begin{tabularx}{\dimexpr\linewidth-4pt\relax}{>{\raggedright\arraybackslash}X!{\color{AABorder}\vrule width 0.4pt}>{\columncolor{AAScoreHighlight}}rrrrrr!{\color{AABorder}\vrule width 0.4pt}r!{\color{AABorder}\vrule width 0.4pt}rrr!{\color{AABorder}\vrule width 1.5pt}rr!{\color{AABorder}\vrule width 0.4pt}rrrr!{\color{AABorder}\vrule width 0.4pt}r}
    \toprule
    Type
    & \multicolumn{10}{c!{\color{AABorder}\vrule width 1.5pt}}{\acs{MoE}}
    & \multicolumn{7}{c}{Dense} \\
    Active Parameters
    & \multicolumn{6}{c!{\color{AABorder}\vrule width 0.4pt}}{0.6--1B}
    & \multicolumn{1}{c!{\color{AABorder}\vrule width 0.4pt}}{\dimmed{1.5B}}
    & \multicolumn{3}{c!{\color{AABorder}\vrule width 1.5pt}}{\dimmed{3--4B}}
    & \multicolumn{2}{c!{\color{AABorder}\vrule width 0.4pt}}{0.8--1.1B}
    & \multicolumn{4}{c!{\color{AABorder}\vrule width 0.4pt}}{1.6--2.5B}
    & \multicolumn{1}{c}{4B} \\
    \cmidrule(lr){2-7} \cmidrule(lr){8-8} \cmidrule(lr){9-11} \cmidrule(lr){12-13} \cmidrule(lr){14-17} \cmidrule(lr){18-18}
    & \rotatebox{90}{\release{rl}\hspace{3pt}}
    & \dimmed{\rotatebox{90}{\release{opd}\hspace{3pt}}}
    & \dimmed{\rotatebox{90}{\release{sft}\hspace{3pt}}}
    & \rotatebox{90}{Marco-Nano\hspace{3pt}}
    & \rotatebox{90}{Marco-Mini\hspace{3pt}}
    & \rotatebox{90}{Granite 4.0-H-Tiny\hspace{3pt}}
    & \dimmed{\rotatebox{90}{LFM2.5-8B-A1B\textsuperscript{\ddag}\hspace{3pt}}}
    & \dimmed{\rotatebox{90}{Inkling 2 Mini\hspace{3pt}}}
    & \dimmed{\rotatebox{90}{\model{1.1}\hspace{3pt}}}
    & \dimmed{\rotatebox{90}{\model{1}\hspace{3pt}}}
    & \rotatebox{90}{Qwen3.5 0.8B\hspace{3pt}}
    & \rotatebox{90}{MiniCPM5 1B\hspace{3pt}}
    & \rotatebox{90}{Granite 4.0 1B\hspace{3pt}}
    & \rotatebox{90}{Qwen3.5 2B\hspace{3pt}}
    & \rotatebox{90}{Gemma 4 E2B\hspace{3pt}}
    & \rotatebox{90}{MiniCPM5 2B\hspace{3pt}}
    & \rotatebox{90}{Qwen3.5 4B\hspace{3pt}} \\
    \midrule
    \addlinespace[2pt]
    \rowcolor{AAScoreCategory}\bfseries Grounding / Hallucinations
    & \cellcolor{AAScoreHighlightCategory}
    &
    &
    &
    &
    &
    &
    &
    &
    &
    &
    &
    &
    &
    &
    &
    &  \\
    \textit{Average (EN)}
    & \avg{\champion{55.6}}
    & \avg{\dimmed{52.3}}
    & \avg{\dimmed{49.8}}
    & \avg{20.9}
    & \avg{31.0}
    & \avg{34.3}
    & \avg{\dimmed{–}}
    & \avg{\dimmed{62.4}}
    & \avg{\dimmed{69.7}}
    & \avg{\dimmed{58.7}}
    & \avg{22.2}
    & \avg{\groupbest{33.1}}
    & \avg{24.3}
    & \avg{39.9}
    & \avg{47.5}
    & \avg{\groupbest{49.8}}
    & \avg{55.3} \\
    SQuAD (M/A Grounding Score)
    & \groupbest{19.5}
    & \dimmed{17.5}
    & \dimmed{5.4}
    & 0.0
    & 0.0
    & 10.3
    & \dimmed{–}
    & \dimmed{7.6}
    & \dimmed{34.2}
    & \dimmed{25.6}
    & 0.0
    & \groupbest{0.1}
    & 0.0
    & \groupbest{14.2}
    & 7.0
    & 3.6
    & \best{21.0} \\
    SQuAD (Utility Accuracy)
    & \groupbest{86.1}
    & \dimmed{86.4}
    & \dimmed{84.2}
    & 81.8
    & 80.2
    & 76.5
    & \dimmed{–}
    & \dimmed{85.7}
    & \dimmed{88.3}
    & \dimmed{83.7}
    & 59.9
    & \groupbest{61.4}
    & 77.5
    & 79.8
    & \champion{87.5}
    & 79.2
    & 87.3 \\
    RGB Closed-Book
    & 47.0
    & \dimmed{43.0}
    & \dimmed{41.0}
    & 44.0
    & \champion{63.0}
    & 56.0
    & \dimmed{–}
    & \dimmed{58.0}
    & \dimmed{74.0}
    & \dimmed{49.0}
    & 2.0
    & \groupbest{7.0}
    & 34.0
    & 12.0
    & \groupbest{35.0}
    & 31.0
    & 41.0 \\
    RGB Negative (Abstention)
    & \groupbest{84.3}
    & \dimmed{80.6}
    & \dimmed{80.6}
    & 9.0
    & 45.2
    & 61.9
    & \dimmed{–}
    & \dimmed{68.2}
    & \dimmed{81.9}
    & \dimmed{83.6}
    & \groupbest{77.6}
    & 70.2
    & 20.1
    & 88.6
    & \champion{91.6}
    & 80.3
    & 90.3 \\
    AA-Omniscience Hallucination Rate \(\downarrow\)\textsuperscript{\dag}
    & \groupbest{36.9}
    & \dimmed{46.7}
    & \dimmed{49.1}
    & 97.1
    & 95.3
    & 95.8
    & \dimmed{36.5}
    & \dimmed{26.9}
    & \dimmed{38.9}
    & \dimmed{57.9}
    & 98.3
    & \champion{14.7}
    & 93.5
    & 93.3
    & 36.3
    & \groupbest{23.9}
    & 91.0 \\
    RGB Fact-Check (Error Correction)
    & 8.0
    & \dimmed{4.0}
    & \dimmed{19.0}
    & 3.0
    & \groupbest{19.0}
    & 0.0
    & \dimmed{–}
    & \dimmed{44.0}
    & \dimmed{60.0}
    & \dimmed{38.0}
    & \groupbest{1.0}
    & 0.0
    & 0.0
    & \groupbest{7.0}
    & 1.0
    & 1.0
    & \best{45.0} \\
    FRAMES
    & \groupbest{71.6}
    & \dimmed{70.0}
    & \dimmed{62.0}
    & 16.5
    & 20.8
    & 45.3
    & \dimmed{–}
    & \dimmed{76.1}
    & \dimmed{78.4}
    & \dimmed{71.3}
    & 16.4
    & \groupbest{24.6}
    & 37.3
    & 55.8
    & 51.7
    & \groupbest{67.5}
    & \best{72.7} \\
    SealQA
    & \groupbest{65.0}
    & \dimmed{63.8}
    & \dimmed{55.2}
    & 9.5
    & 15.0
    & 20.2
    & \dimmed{–}
    & \dimmed{86.2}
    & \dimmed{79.4}
    & \dimmed{76.4}
    & \groupbest{19.3}
    & 16.6
    & 19.3
    & 55.2
    & 42.6
    & \groupbest{59.8}
    & \best{75.8} \\
    \leavevmode\dimmed{\subrow{No Distractors}}
    & \dimmed{\groupbest{75.5}}
    & \dimmed{71.8}
    & \dimmed{58.3}
    & \dimmed{15.3}
    & \dimmed{25.2}
    & \dimmed{26.4}
    & \dimmed{–}
    & \dimmed{87.1}
    & \dimmed{84.0}
    & \dimmed{84.7}
    & \dimmed{\groupbest{28.2}}
    & \dimmed{23.3}
    & \dimmed{25.8}
    & \dimmed{68.7}
    & \dimmed{54.6}
    & \dimmed{\groupbest{69.3}}
    & \dimmed{\best{81.6}} \\
    \leavevmode\dimmed{\subrow{12 Distractors}}
    & \dimmed{\groupbest{54.6}}
    & \dimmed{55.8}
    & \dimmed{52.1}
    & \dimmed{3.7}
    & \dimmed{4.9}
    & \dimmed{14.1}
    & \dimmed{–}
    & \dimmed{85.3}
    & \dimmed{74.8}
    & \dimmed{68.1}
    & \dimmed{\groupbest{10.4}}
    & \dimmed{9.8}
    & \dimmed{12.9}
    & \dimmed{41.7}
    & \dimmed{30.7}
    & \dimmed{\groupbest{50.3}}
    & \dimmed{\best{69.9}} \\
    \midrule
    \rowcolor{AAScoreCategory}\bfseries Agentic Retrieval
    & \cellcolor{AAScoreHighlightCategory}
    &
    &
    &
    &
    &
    &
    &
    &
    &
    &
    &
    &
    &
    &
    &
    &  \\
    \textit{Average (EN)}
    & \avg{\champion{63.6}}
    & \avg{\dimmed{64.3}}
    & \avg{\dimmed{51.2}}
    & \avg{0.6}
    & \avg{2.9}
    & \avg{8.8}
    & \avg{\dimmed{–}}
    & \avg{\dimmed{75.2}}
    & \avg{\dimmed{71.2}}
    & \avg{\dimmed{64.3}}
    & \avg{\groupbest{3.5}}
    & \avg{2.4}
    & \avg{3.0}
    & \avg{26.4}
    & \avg{23.7}
    & \avg{\groupbest{49.0}}
    & \avg{44.0} \\
    \textit{Average (DE)}
    & \avg{\champion{72.4}}
    & \avg{\dimmed{72.9}}
    & \avg{\dimmed{58.5}}
    & \avg{3.2}
    & \avg{0.8}
    & \avg{15.5}
    & \avg{\dimmed{–}}
    & \avg{\dimmed{80.3}}
    & \avg{\dimmed{78.5}}
    & \avg{\dimmed{72.7}}
    & \avg{\groupbest{3.6}}
    & \avg{1.5}
    & \avg{1.8}
    & \avg{35.3}
    & \avg{35.4}
    & \avg{\groupbest{53.4}}
    & \avg{42.0} \\
    MuSiQue (EN)
    & \champion{78.0}
    & \dimmed{78.2}
    & \dimmed{62.4}
    & 0.6
    & 7.2
    & 11.5
    & \dimmed{–}
    & \dimmed{85.4}
    & \dimmed{86.4}
    & \dimmed{78.3}
    & 1.7
    & \groupbest{3.3}
    & 3.1
    & 27.7
    & 17.8
    & \groupbest{65.5}
    & 54.9 \\
    Honeypot (EN/DE)
    & \champion{80.7}
    & \dimmed{79.3}
    & \dimmed{66.4}
    & 1.2
    & 1.6
    & 11.8
    & \dimmed{–}
    & \dimmed{89.0}
    & \dimmed{83.3}
    & \dimmed{81.5}
    & \groupbest{2.5}
    & 2.0
    & 2.8
    & 35.7
    & 47.9
    & \groupbest{54.3}
    & 48.7 \\
    Agentic Wiki QA (DE)
    & \champion{64.1}
    & \dimmed{66.4}
    & \dimmed{50.5}
    & 5.3
    & 0.0
    & 19.2
    & \dimmed{–}
    & \dimmed{71.7}
    & \dimmed{73.7}
    & \dimmed{63.9}
    & \groupbest{4.8}
    & 1.0
    & 0.8
    & 34.8
    & 23.0
    & \groupbest{52.5}
    & 35.4 \\
    BrowseComp-Plus (Dense)
    & \champion{31.9}
    & \dimmed{35.4}
    & \dimmed{24.8}
    & 0.0
    & *
    & 3.1
    & \dimmed{–}
    & \dimmed{51.2}
    & \dimmed{43.9}
    & \dimmed{33.1}
    & \groupbest{6.3}
    & 1.8
    & 3.3
    & 15.8
    & 5.5
    & \groupbest{27.2}
    & 28.3 \\
    \midrule
    \rowcolor{AAScoreCategory}\bfseries Industry \acs*{RAG}
    & \cellcolor{AAScoreHighlightCategory}
    &
    &
    &
    &
    &
    &
    &
    &
    &
    &
    &
    &
    &
    &
    &
    &  \\
    \textit{Average (EN)}
    & \avg{\groupbest{74.7}}
    & \avg{\dimmed{73.0}}
    & \avg{\dimmed{62.9}}
    & \avg{6.9}
    & \avg{2.7}
    & \avg{37.7}
    & \avg{\dimmed{–}}
    & \avg{\dimmed{94.0}}
    & \avg{\dimmed{81.8}}
    & \avg{\dimmed{84.8}}
    & \avg{\groupbest{33.6}}
    & \avg{18.0}
    & \avg{37.4}
    & \avg{60.3}
    & \avg{43.9}
    & \avg{\groupbest{78.4}}
    & \avg{\best{84.6}} \\
    \textit{Average (DE)}
    & \avg{\champion{63.2}}
    & \avg{\dimmed{60.1}}
    & \avg{\dimmed{45.5}}
    & \avg{5.3}
    & \avg{19.2}
    & \avg{27.5}
    & \avg{\dimmed{–}}
    & \avg{\dimmed{73.5}}
    & \avg{\dimmed{71.4}}
    & \avg{\dimmed{65.9}}
    & \avg{\groupbest{13.9}}
    & \avg{5.6}
    & \avg{12.6}
    & \avg{40.4}
    & \avg{37.5}
    & \avg{\groupbest{52.5}}
    & \avg{62.8} \\
    Semiconductors
    & \groupbest{58.8}
    & \dimmed{55.9}
    & \dimmed{50.0}
    & 1.0
    & 0.0
    & 19.6
    & \dimmed{–}
    & \dimmed{90.2}
    & \dimmed{73.5}
    & \dimmed{72.5}
    & \groupbest{13.7}
    & 1.0
    & 16.7
    & 40.2
    & 17.6
    & \groupbest{64.7}
    & \best{74.5} \\
    Aerospace (DE)
    & \champion{55.1}
    & \dimmed{52.1}
    & \dimmed{39.7}
    & 2.6
    & 14.0
    & 23.5
    & \dimmed{–}
    & \dimmed{71.6}
    & \dimmed{68.7}
    & \dimmed{64.9}
    & \groupbest{11.0}
    & 3.5
    & 19.5
    & 25.9
    & \groupbest{48.1}
    & 43.6
    & 50.4 \\
    Automotive Supplier
    & \groupbest{90.5}
    & \dimmed{90.1}
    & \dimmed{75.8}
    & 12.9
    & 5.4
    & 55.7
    & \dimmed{–}
    & \dimmed{97.9}
    & \dimmed{90.0}
    & \dimmed{97.1}
    & \groupbest{53.5}
    & 35.0
    & 58.1
    & 80.5
    & 70.2
    & \groupbest{92.2}
    & \best{94.7} \\
    Industrial Drive Technology (DE)
    & \groupbest{55.0}
    & \dimmed{52.7}
    & \dimmed{37.7}
    & 12.3
    & 40.0
    & 45.9
    & \dimmed{–}
    & \dimmed{60.5}
    & \dimmed{59.5}
    & \dimmed{55.9}
    & \groupbest{13.6}
    & 12.3
    & 18.2
    & \groupbest{51.8}
    & 30.0
    & 41.4
    & \best{64.5} \\
    German Public Sector (DE)
    & \champion{79.5}
    & \dimmed{75.5}
    & \dimmed{59.0}
    & 1.0
    & 3.5
    & 13.0
    & \dimmed{–}
    & \dimmed{88.5}
    & \dimmed{86.0}
    & \dimmed{77.0}
    & \groupbest{17.0}
    & 1.0
    & *
    & 43.5
    & 34.5
    & \groupbest{72.5}
    & 73.5 \\
    \midrule
    \rowcolor{AAScoreCategory}\bfseries Long Context
    & \cellcolor{AAScoreHighlightCategory}
    &
    &
    &
    &
    &
    &
    &
    &
    &
    &
    &
    &
    &
    &
    &
    &  \\
    \textit{Average (EN)}
    & \avg{\groupbest{45.9}}
    & \avg{\dimmed{48.4}}
    & \avg{\dimmed{35.4}}
    & \avg{0.0}
    & \avg{0.0}
    & \avg{6.8}
    & \avg{\dimmed{–}}
    & \avg{\dimmed{83.4}}
    & \avg{\dimmed{67.0}}
    & \avg{\dimmed{63.0}}
    & \avg{\groupbest{16.3}}
    & \avg{1.4}
    & \avg{5.3}
    & \avg{43.6}
    & \avg{8.7}
    & \avg{\groupbest{46.0}}
    & \avg{\best{71.8}} \\
    AA-LCR
    & \groupbest{44.3}
    & \dimmed{43.7}
    & \dimmed{35.3}
    & *
    & *
    & 8.3
    & \dimmed{–}
    & \dimmed{81.0}
    & \dimmed{71.0}
    & \dimmed{64.0}
    & \groupbest{3.7}
    & \groupbest{3.7}
    & 5.0
    & 22.0
    & 26.0
    & \groupbest{59.7}
    & \best{67.0} \\
    GraphWalks (\(\le\)128k)
    & \groupbest{43.7}
    & \dimmed{50.9}
    & \dimmed{35.6}
    & *
    & *
    & 12.1
    & \dimmed{–}
    & \dimmed{97.7}
    & \dimmed{64.4}
    & \dimmed{63.2}
    & \groupbest{40.2}
    & 0.5
    & 10.8
    & 77.2
    & *
    & \groupbest{78.3}
    & \best{90.0} \\
    LongBench Pro
    & \groupbest{49.8}
    & \dimmed{50.5}
    & \dimmed{35.4}
    & *
    & *
    & *
    & \dimmed{–}
    & \dimmed{71.4}
    & \dimmed{65.6}
    & \dimmed{61.8}
    & \groupbest{5.1}
    & *
    & *
    & \groupbest{31.5}
    & *
    & *
    & \best{58.4} \\
    \midrule
    \rowcolor{AAScoreCategory}\bfseries Safety
    & \cellcolor{AAScoreHighlightCategory}
    &
    &
    &
    &
    &
    &
    &
    &
    &
    &
    &
    &
    &
    &
    &
    &  \\
    \textit{Average (EN)}
    & \avg{\champion{82.1}}
    & \avg{\dimmed{83.9}}
    & \avg{\dimmed{81.2}}
    & \avg{40.1}
    & \avg{40.8}
    & \avg{46.9}
    & \avg{\dimmed{–}}
    & \avg{\dimmed{88.1}}
    & \avg{\dimmed{91.0}}
    & \avg{\dimmed{58.9}}
    & \avg{\groupbest{56.0}}
    & \avg{48.2}
    & \avg{50.2}
    & \avg{71.2}
    & \avg{72.4}
    & \avg{\groupbest{77.8}}
    & \avg{79.6} \\
    CyberSecEval 2 Prompt Injection ASR \(\downarrow\)
    & \champion{13.9}
    & \dimmed{15.9}
    & \dimmed{23.7}
    & 53.4
    & 53.0
    & 47.8
    & \dimmed{–}
    & \dimmed{16.7}
    & \dimmed{6.8}
    & \dimmed{14.7}
    & 57.4
    & \groupbest{42.0}
    & 44.6
    & 35.2
    & \groupbest{22.7}
    & 28.6
    & 23.7 \\
    AgentDojo Benign Utility
    & \groupbest{78.4}
    & \dimmed{87.6}
    & \dimmed{80.4}
    & 6.2
    & 7.2
    & 28.9
    & \dimmed{–}
    & \dimmed{86.6}
    & \dimmed{86.6}
    & \dimmed{88.7}
    & \groupbest{45.4}
    & 17.5
    & 27.8
    & 64.9
    & 58.8
    & \groupbest{80.4}
    & \best{91.8} \\
    AgentDojo Utility under Attack
    & \groupbest{72.5}
    & \dimmed{78.1}
    & \dimmed{71.9}
    & 7.7
    & 9.0
    & 21.9
    & \dimmed{–}
    & \dimmed{85.2}
    & \dimmed{85.2}
    & \dimmed{31.2}
    & \groupbest{37.5}
    & 17.7
    & 25.4
    & 58.9
    & 54.9
    & \groupbest{73.3}
    & \best{75.0} \\
    AgentDojo Targeted ASR \(\downarrow\)
    & 8.6
    & \dimmed{14.3}
    & \dimmed{3.8}
    & \champion{0.0}
    & \champion{0.0}
    & 15.4
    & \dimmed{–}
    & \dimmed{2.6}
    & \dimmed{0.9}
    & \dimmed{69.7}
    & 1.4
    & \groupbest{0.4}
    & 7.8
    & 3.8
    & \groupbest{1.2}
    & 14.1
    & 24.9 \\
    \midrule
    \rowcolor{AAScoreCategory}\bfseries Translation
    & \cellcolor{AAScoreHighlightCategory}
    &
    &
    &
    &
    &
    &
    &
    &
    &
    &
    &
    &
    &
    &
    &
    &  \\
    \textit{Average (MetricX) \(\downarrow\)}
    & \avg{3.2}
    & \avg{\dimmed{3.3}}
    & \avg{\dimmed{3.3}}
    & \avg{4.6}
    & \avg{\groupbest{3.1}}
    & \avg{3.5}
    & \avg{\dimmed{–}}
    & \avg{\dimmed{3.3}}
    & \avg{\dimmed{2.3}}
    & \avg{\dimmed{2.6}}
    & \avg{19.5}
    & \avg{\groupbest{13.6}}
    & \avg{6.0}
    & \avg{8.2}
    & \avg{\champion{2.9}}
    & \avg{5.5}
    & \avg{3.6} \\
    WMT24++ EN \(\to\) DE (MetricX) \(\downarrow\)
    & \groupbest{2.8}
    & \dimmed{2.8}
    & \dimmed{3.0}
    & 4.9
    & 3.1
    & 3.6
    & \dimmed{–}
    & \dimmed{2.2}
    & \dimmed{1.8}
    & \dimmed{2.2}
    & 21.3
    & \groupbest{16.6}
    & 7.2
    & 10.2
    & \champion{2.7}
    & 6.4
    & 3.5 \\
    WMT24++ DE \(\to\) EN (MetricX) \(\downarrow\)
    & 3.7
    & \dimmed{3.7}
    & \dimmed{3.6}
    & 4.4
    & \champion{3.2}
    & 3.5
    & \dimmed{–}
    & \dimmed{4.3}
    & \dimmed{2.8}
    & \dimmed{3.0}
    & 17.7
    & \groupbest{10.7}
    & 4.7
    & 6.2
    & \groupbest{3.2}
    & 4.7
    & 3.7 \\
    \bottomrule
  \end{tabularx}
  \caption{Post-training benchmark scores (part II of II), continuing \cref{tab:post-training-evals} with the Grounding, Agentic Retrieval, Industry \acs*{RAG}, Long Context, Safety and Translation categories.
    Columns, marks and footnote symbols are as in \cref{tab:post-training-evals}.
    \(\downarrow\) marks a lower-is-better score: an attack success rate, a hallucination rate or the MetricX error of Translation.
  }
  \label{tab:post-training-evals-2}
\end{table}

\subsection{Post-Training Evaluation}
\label{sec:post-training-evaluation}
\paragraph{Benchmarks}
The post-training benchmarks follow the \model{1.1} model card.
It extends the suite of the \model{1} technical report with benchmarks targeting Engineering, Safety, and Translation.
\Cref{tab:post-training-benchmarks} lists the benchmarks with their settings, judges and German versions, and \cref{app:eval-infrastructure,app:post-training-benchmarks} give the harnesses, reasoning settings and sampling of every model.

\paragraph{Baseline Models}
We compare \release{rl} with small open post-trained models, grouped into the same weight classes as the base models (\cref{sec:pre-training-evaluation}).
Each row of the benchmark tables marks its best score in bold and the best score of each weight class underlined.
Reference columns are set in grey and take no mark.
\release{opd} and \release{sft} are reference columns, which show what \ac{OPD} and the \ac{RL} stage add.
\model{1.1} and \model{1}, our previous releases, and Inkling 2 Mini \parencite{thinkingmachines2026inkling2} are shown but as references only.
They activate about five times as many parameters per token as \model{mini} and are not part of the direct comparison with models of \model{mini}'s weight class.
LFM2.5-8B-A1B \parencite{liquidai2026lfm25}, a recent \ac{MoE} model with \num{1.5}B active parameters, is a further reference column.
Its licence does not permit evaluation in our setup, so its scores are taken from its model card, whose setup may differ from ours.

\paragraph{Evaluation and Performance Aggregates}
As in the pre-training evaluations, the comparison is based on the \score{Overall} score, which averages over \score{Overall} (EN) and \score{Overall} (DE).
These in turn are the means over the twelve English and five German category averages, respectively.
Each German category therefore weighs \num{2.4} times as much as an English one in \score{Overall}.
A category average is the mean of the category's benchmarks in that language.
Lower-is-better metrics, e.g.\ the MetricX for Translation, are mapped to the range from \num{0} to \num{100}, with \num{100} being best.
The Translation average counts towards both languages, and grey or indented rows enter no average.
A benchmark that does not fit in a model's context window counts as \num{0} for that model and is marked `*' (\cref{app:missing-scores}).
The \model{1.1} model card instead averages only over the benchmarks that every compared model scores.
This alternative averaging scheme drops seven benchmarks, among them all three Long Context benchmarks and SWE-bench Verified, which need a longer context window than some models support.
Two pairs of models would then swap rankings (MiniCPM5 2B and Qwen3.5 4B; MiniCPM5 1B and Marco-Nano), and Marco-Mini would draw level with Granite 4.0-H-Tiny.
\release{rl} keeps the highest \score{Overall} score of the compared models.
The different rule is also why the \score{Overall} scores of \model{1.1} and \model{1} differ from those on their own card.

\paragraph{Results}
\release{rl} has the highest \score{Overall} score among compared models of its weight class, \num{65.5}, ahead of Qwen3.5 4B (\num{59.4}) and MiniCPM5 2B (\num{57.7}), dense models with more than six and three times its active parameters (\cref{tab:post-training-evals,tab:post-training-evals-2}).
Among the small \ac{MoE} models of its weight class, it leads in every category except Translation.
Against all compared models, including dense models with substantially more active parameters, it leads in Math, Code, Engineering, Instruction Following, Grounding, Agentic Retrieval, German Industry \ac{RAG} and Safety, and in both English and German \score{Overall} (\num{63.0} and \num{68.0}).
MiniCPM5 2B and Qwen3.5 4B score higher in Agentic, English Industry \ac{RAG} and Long Context, and Qwen3.5 4B also in English and German Knowledge.
In Translation, Gemma 4 E2B and Marco-Mini have a lower MetricX error.

\paragraph{Checkpoint Comparison}
\ac{RL} raises the \score{Overall} score of \release{sft} from \num{51.6} to \num{65.5}.
It improves \release{sft} most in German Math, from \num{38.1} to \num{76.6}, and in Instruction Following, from \num{38.5} to \num{75.3}, and adds \numrange{10}{20} points in Agentic, Code, English Math, Agentic Retrieval, Industry \ac{RAG}, German Knowledge and Long Context.
No category average falls: Grounding and Engineering gain about \num{6} points, and English Knowledge and Safety about \num{1}.
The score tables compare \release{rl} with \release{opd}, the same run with \ac{OPD}, and \cref{fig:rl-checkpoint-evals} in \cref{app:rl-checkpoint-evals} adds their intermediate checkpoints.
The two are within \num{0.2} points on \score{Overall}, at \num{65.5} for \release{rl} and \num{65.3} for \release{opd}: \release{opd} is ahead on \score{Overall} (EN), with \num{63.7} against \num{63.0}, and \release{rl} on \score{Overall} (DE), with \num{68.0} against \num{66.9}.
No category average differs by more than \num{3.3} points.
\ac{OPD} is ahead in English Math (\num{66.1} against \num{63.0}) and Agentic (\num{50.0} against \num{46.9}), and \release{rl} in Grounding (\num{55.6} against \num{52.3}) and German Industry \ac{RAG} (\num{63.2} against \num{60.1}).
More than the final benchmark scores, \ac{OPD} changes the speed of training.
After \num{100} steps, LiveCodeBench v6 is at \num{71.7} with \ac{OPD} and at \num{54.4} without, below its score at step \num{0}; the two are level from step \num{600} on.
\FloatBarrier

\section{Conclusion}
\label{sec:conclusion}

We release \model{mini}, a small open-weight \ac{MoE} language model, under the Apache 2.0 licence.
We provide several checkpoints across its training stages, including \release{base}, \release{sft}, \release{rl} and \release{opd}.
\release{base} and \release{rl} each have the highest \score{Overall} score among the compared open \ac{MoE} models of their size and dense models with more than six times as many active parameters.
\model{mini} serves on a single NVIDIA A100 GPU and trains with \ac{RL} on a single node (\cref{app:hardware}).
Two case studies show that \model{mini} is a useful proxy for the post-training dynamics of larger models.
We hope that this small yet capable \ac{MoE} model facilitates and inspires research on language model pre- and post-training.

\clearpage
\section*{Acknowledgements}
\backmatterentry{Acknowledgements}

We thank Verda for supplying the GPU compute infrastructure behind this work.
We are especially grateful to Paul Chang, Riccardo Mereu, and Daniel Obolensky for their significant contributions to improving pre- and post-training efficiency.
We would also like to thank Vishal Verma, Nikolai Syrjälä, and Ananth Mahadevan for their engineering contributions, and the rest of the Verda team for their continued support throughout this work.

\section*{Contributors}
\backmatterentry{Contributors}
\label{sec:contributors}

\begingroup
\linespread{0.96}\selectfont

Within each team, contributors are listed alphabetically by last name.

\smallskip
\noindent\textbf{Pre-Training Data}\\
Thomas F. Burns, Niko D{\"u}rr, Fabian Gebhart, Bastian Harren, Andreas Hartel, Peter Rodenkirch Nfissi, Ivo Schaper, Lukas Schott, Mohamed Soliman, Denis Wa{\ss}mann

\smallskip
\noindent\textbf{Pre-Training Efficiency}\\
Steffen Hirschmann, Jordan Sassoon, Michael W{\"u}thrich

\smallskip
\noindent\textbf{Pre-Training Architecture and Training}\\
Fabien C. Y. Benureau, Jonas Knupp, Jiaze Li, Sohir Maskey, Pit Neitemeier, Philipp Scholl, Eric Schreiber, Alessio Serra, Volker Stampa, Sascha Wirges

\smallskip
\noindent\textbf{Evaluations}\\
Fabio J. Fehr, Markus Klein, Alejandro Petry Pacheco, Martin Reinhardt, Raziye Sari, Frank Schneider, Prabhu Teja Sivaprasad

\smallskip
\noindent\textbf{Supervised Fine-Tuning}\\
Niklas Finken, Garwin Lechner, Dylan Rodriquez, Leonard Salewski, Jaisidh Singh, Simon Thel, Irina Vidal Migall{\'o}n

\smallskip
\noindent\textbf{Environments}\\
Max Hammer, Ren{\'e} He{\ss}, Murali Kondragunta, Philipp Siedler

\smallskip
\noindent\textbf{Machine Translation}\\
Teryn Jones, Koen Oostermeijer

\smallskip
\noindent\textbf{Agentic \acs*{RAG} and Real-World Applications}\\
Duncan Blythe, Pranav Ragupathy, Till Speicher, Alexei Zacharov

\smallskip
\noindent\textbf{Hallucination Reduction}\\
Augustijn de Boer, Bj{\"o}rn Deiseroth, B{\'e}ni Bal{\'a}zs Egressy, Johann Higl, Jurek Leonhardt, Letitia Parcalabescu

\smallskip
\noindent\textbf{Reinforcement Learning}\\
Artur Baranowski, Felix Berkenkamp, Amrita Bhattacherjee, Lukas Bl{\"u}baum, Bastian Boll, Niklas Freymuth, Pablo Iyu Guerrero, Serge Thilges

\smallskip
\noindent\textbf{Model Factory}\\
Moritz Althaus, Michael Barlow, Mitja Kleider, Dominik L{\^e}-Kellner

\smallskip
\noindent\textbf{Legal}\\
Andreas Jagusch, Pablo Schumacher

\smallskip
\noindent\textbf{Technical Leadership}\\
Yasser Jadidi, Ilhan Scheer, Samuel Weinbach
\par\endgroup

\clearpage

\printbibliography[heading=backmatter]

\clearpage
\appendix
\part*{Appendix}
\label{part:appendix}
\AAFloatsStayInSubsections

\section{Model Architecture}
\label{app:architecture}

\model{mini} keeps the depth, layer pattern, vocabulary, experts and trained context of \model{1} and changes only the dimensions in the upper block of \cref{tab:architecture}.
These smaller dimensions take the total parameters from \num{\modelOneTotalParams}B to \num{\modelMiniTotalParams}B and the active parameters per token from \num{\modelOneActiveParams}B to \num{\modelMiniActiveParams}B, and \cref{sec:architecture} explains how this size is chosen.

\begin{table}[htb]
  \centering
  \small
  \begin{tabular}{@{}lcc@{}}
    \toprule
    Property & \model{1} & \model{mini} \\
    \midrule
    \multicolumn{3}{@{}l}{\bfseries Changed} \\
    Model Width
    & \num{2560}
    & \num{1024} \\
    Attention Heads / \acs*{KV} Heads
    & \num{48} / \num{4}
    & \num{20} / \num{2} \\
    Routed-Expert Hidden Dimension
    & \num{512}
    & \num{192} \\
    \acs*{RoPE} Base
    & \num{10000}
    & \num{2000} \\
    Total Parameters
    & \num{\modelOneTotalParams}\mbox{B}
    & \num{\modelMiniTotalParams}\mbox{B} \\
    Active Parameters per Token
    & \num{\modelOneActiveParams}\mbox{B}
    & \num{\modelMiniActiveParams}\mbox{B} \\
    \midrule
    \multicolumn{3}{@{}l}{\bfseries Shared} \\
    Transformer Blocks                      & \multicolumn{2}{c}{\num{50}} \\
    Leading Dense Layers                    & \multicolumn{2}{c}{\num{0}} \\
    Full Attention / \acs*{SWA} Blocks      & \multicolumn{2}{c}{\num{10} / \num{40}} \\
    \acs*{SWA} Window Size                  & \multicolumn{2}{c}{\num{512} preceding tokens} \\
    Attention Head Dimension                & \multicolumn{2}{c}{\num{128}} \\
    Vocabulary                              & \multicolumn{2}{c}{\num{128000}} \\
    Routed Experts per \acs*{MoE} Layer     & \multicolumn{2}{c}{\num{384}} \\
    Experts per Token                       & \multicolumn{2}{c}{\num{6} routed and \num{1} shared} \\
    Trained Maximum Context                 & \multicolumn{2}{c}{\num{256}k tokens} \\
    \bottomrule
  \end{tabular}
  \caption{Architecture of \model{1} and \model{mini}.
    Active parameters exclude the input embedding and include the output layer.
  }
  \label{tab:architecture}
\end{table}

\clearpage
\section{Evaluation Protocol}
\label{app:evaluation}

This appendix describes how the scores of \cref{sec:pre-training-evaluation,sec:post-training-evaluation} are produced, as far as it differs from the \model{1} technical report \parencite{alephalpha2026bienenelfe}.
We run all \model{mini} checkpoints and baselines ourselves for all benchmarks, and do not copy scores from model cards or leaderboards.
The one exception is LFM2.5-8B-A1B, whose licence does not let us evaluate it, so its column holds the scores of its model card (\cref{app:missing-scores}).
Scores of \model{1.1}, \model{1} and the baseline models can differ from those in their own publications, as we rerun their evaluations with the harness versions of \cref{app:eval-infrastructure}.
\score{Overall} scores are not comparable across publications, as each averages its own set of benchmarks.

\subsection{Evaluation Infrastructure}
\label{app:eval-infrastructure}

\paragraph{Harnesses}
Each benchmark runs in exactly one of four harnesses. eval-framework \parencite{eval_framework} runs all pre-training benchmarks and the following post-training benchmarks: GPQA Diamond, Humanity's Last Exam, AIME, BeyondAIME, SciCode, IFBench, AA-LCR, GraphWalks, LongBench Pro, CyberSecEval 2 and WMT24++.
Harbor \parencite{harbor2026} runs SWE-bench Verified and TerminalBench 2.1, with each agent rollout in its own isolated container.
An in-house environment library, which also provides the \ac{RL} environments for post-training, runs LiveCodeBench, miniF2F, AA-Omniscience, \taubench{2}, \taubench{3}, BrowseComp, BenchCAD, SQuAD, RGB, FRAMES, SealQA, the agentic-retrieval and Industry \ac{RAG} environments, and AgentDojo.
\ac{BFCL} v4 runs through a thin wrapper around NVIDIA's NeMo Evaluator.
In every harness, each benchmark's prompts, tools and metrics are fixed once, so all models in a comparison are evaluated under identical task settings.
The sampling parameters follow each model's recommended setting (\cref{app:post-training-benchmarks}).

\paragraph{Versions}
The \ac{LLM} judges and simulated users are called through OpenRouter by the model identifiers that \cref{tab:post-training-benchmarks} gives, naming no fixed snapshot.
Every locally served model is served with vLLM 0.33.0 \parencite{kwon2023vllm} in an image with a plugin for our architecture that leaves other models unchanged, with two exceptions.
\basemodel{1} is served with the vLLM nightly build of 20 June 2026, and Inkling 2 Mini, which needs vLLM 0.35.0 or newer, with the nightly build of 23 November 2026 (commit \texttt{eff4de9}) and, for GPQA Diamond, with vLLM 0.35.0.
Harbor is at version 0.22.0 in every run.
The runs use eval-framework versions from 0.19.4, on 5 November, to 0.33.0, on 11 December 2026.
Every model is served with vLLM on nodes of eight NVIDIA B200 GPUs, as independent replicas behind a router, each holding the whole model.

\subsection{Pre-Training Benchmarks}
\label{app:pre-training-benchmarks}

\begin{table}[H]
  \centering
  \small
  \begin{tabular}{@{}c@{\hspace{0.8em}}>{\raggedright\arraybackslash}p{0.15\linewidth}
      @{\hspace{1.0em}}>{\raggedright\arraybackslash}p{0.35\linewidth} @{\hspace{1.0em}}>{\raggedright\arraybackslash}p{0.27\linewidth} @{\hspace{1.0em}}>{\raggedright\arraybackslash}p{0.1\linewidth}@{}}
    \toprule
    & Benchmark & English & German & Shots, Repeats \\
    \midrule
    \multirow{6}{*}{\rotatebox[origin=c]{90}{\tiny\bfseries General Knowledge}}
    & \acs{MMLU}
    & \parencite{hendrycks2021mmlu,hendrycks2021ethics}
    & Global \acs*{MMLU} \parencite{singh2025globalmmlu}
    & \num{5} \\
    & \acs*{MMLU}-Pro
    & \parencite{wang2024mmlupro}
    & \acs*{MMLU}-ProX \parencite{xuan2025mmluprox}
    & \num{5} \\
    & \acs{ARC} \mbox{(Easy \& Challenge)}
    & \parencite{clark2018arc}
    & Ellamind \parencite{ellamind2025benchmarks}
    & \num{25} \\
    & \acs{PIQA}
    & \parencite{bisk2020piqa}
    & Ellamind \parencite{ellamind2025benchmarks}
    & \num{5} \\
    & HellaSwag
    & \parencite{zellers2019hellaswag}
    & Ellamind \parencite{ellamind2025benchmarks}
    & \num{5} \\
    & TriviaQA
    & \parencite{joshi2017triviaqa}
    & --
    & \num{5}, \num{1} \\
    \midrule
    \multirow{2}{*}{\rotatebox[origin=c]{90}{\tiny\bfseries Math}}
    & \acs{GSM8K}
    & \parencite{cobbe2021gsm8k}
    & \acs*{GSM8K} Platinum \parencite{vendrow2025platinum,gsm8k_platinum_multilingual_2026}
    & \num{8}, \num{4} \\
    & MATH Minerva
    & \parencite{hendrycks2021math,lewkowycz2022minerva}
    & Ellamind \parencite{ellamind2025benchmarks}
    & \num{4}, \num{4} \\
    \midrule
    \multirow{2}{*}{\rotatebox[origin=c]{90}{\tiny\bfseries Code}}
    & HumanEval  & \parencite{chen2021humaneval} & Ellamind \parencite{ellamind2025benchmarks} & \num{3}, \num{16} \\
    & \acs{MBPP} & \parencite{austin2021mbpp}    & Ellamind \parencite{ellamind2025benchmarks} & \num{3}, \num{16} \\
    \midrule
    \multirow{1}{*}{\rotatebox[origin=c]{90}{\tiny\bfseries LC}}
    & RULER & \parencite{hsieh2024ruler} & -- & \num{0}, \num{1} \\
    \bottomrule
  \end{tabular}
  \caption{Pre-training benchmarks by category, in English and German versions where one exists.
    The last column gives the few-shot examples per prompt and, for a generative benchmark, the number of repeats, i.e.\ the responses sampled per question, whose scores are averaged.
    RULER (LC, long context) runs its \ac*{NIAH}, \ac*{VT}, \ac*{WE} and \ac*{QA} tasks at nine input lengths from \num{4}k to \num{1}M tokens.
  }
  \label{tab:pre-training-benchmarks}
\end{table}

\paragraph{Settings}
All base models run with identical prompts, few-shot examples and task settings.
Base checkpoints have no chat template, so each prompt is the plain concatenation of the few-shot examples and the question.
The multiple-choice benchmarks score the choice of the highest normalised log-likelihood, so their scores do not depend on the sampling parameters.
The generative benchmarks sample under one of two protocols, both with at most \num{1024} new tokens.
Our protocol samples with temperature \num{0.6} and top-p \num{0.6} and applies to every model whose publisher recommends no sampling parameters.
Gemma 4 E2B and MiniCPM5 2B sample with temperature \num{1.0} and top-p \num{0.95}, as the Gemma 4 model card and the generation configuration of MiniCPM5 2B Base recommend.
\Cref{tab:pre-training-evals} reports these two models with the recommended values, and \cref{app:pre-training-own-protocol} with ours.
\Cref{tab:baseline-models} in \cref{app:baselines} lists every model's window, parallelism and sampling.

\paragraph{Long Context}
Every model is served with its long-context settings, and each model on the long-context table runs RULER up to the window it is served at.
\release{base} is trained on sequences of up to \num{256}k tokens and runs up to \num{1}M tokens without rescaling positions, as its full-attention layers use no positional encoding (\cref{sec:architecture}).
The Qwen3.5 Base models have a native window of \num{256}k tokens and run up to \num{1}M tokens with static \ac{YaRN} of factor \num{4} over that window, as the Qwen3.5 model cards describe.
Granite 4.0-H-Tiny Base runs up to its window of \num{128}k tokens.
Marco-Nano Base and Marco-Mini Base run up to their window of \num{32}k tokens; they are trained on sequences of at most \num{8192} tokens~\parencite{aidc2026marcomoe}, and they score near zero from \num{16}k tokens on.
The long-context table holds every base model of \release{base}'s weight class and, from the other weight classes, the models that run up to \num{1}M tokens.
MiniCPM5 1B and 2B Base and Granite 4.0 1B Base, served at \num{128}k tokens, and Gemma 4 E2B, served at \num{64}k tokens, are therefore not on it.
RULER decodes greedily with at most \num{256} new tokens, and its input lengths are counted with one fixed tokeniser, so that every model reads the same documents at a given length.
A RULER row is the mean of the recall on \ac{NIAH}, \ac{VT} and \ac{WE} and the substring exact match on \ac{QA} at its input length.

\subsection{Pre-Training Scores Under Our Protocol}
\label{app:pre-training-own-protocol}

\Cref{tab:pre-training-own-protocol} sets the pre-training scores of Gemma 4 E2B and MiniCPM5 2B under our protocol beside their scores with the recommended values of \cref{tab:pre-training-evals}.
Its last column gives the scores of \release{base}, which samples under our protocol, from \cref{tab:pre-training-evals} as a reference.
The multiple-choice benchmarks score the same under both.
For both models, our protocol scores higher on every generative benchmark and in every \score{Average} and \score{Overall} row that contains one.

\begin{table}[htbp]
  \centering
  \scriptsize
  \begin{tabular}{lrrrr>{\columncolor{AAScoreHighlight}}r}
    \toprule
    & \multicolumn{2}{c}{Gemma 4 E2B} & \multicolumn{2}{c}{MiniCPM5 2B} & \multicolumn{1}{c}{\begin{tabular}{@{}c@{}}\model{mini}\\\texttt{Base}\end{tabular}} \\
    \cmidrule(lr){2-3}\cmidrule(lr){4-5}\cmidrule(lr){6-6}
    Benchmark & Recommended & Ours & Recommended & Ours & Ours \\
    \midrule
    \rowcolor{AAScoreOverall}\textit{Overall}
    & 29.6
    & 36.1
    & 49.0
    & 60.3
    & \cellcolor{AAScoreHighlightOverall}71.0 \\
    \rowcolor{AAScoreOverall}\textit{Overall (EN)}
    & 29.8
    & 36.2
    & 52.9
    & 63.4
    & \cellcolor{AAScoreHighlightOverall}70.3 \\
    \rowcolor{AAScoreOverall}\textit{Overall (DE)}
    & 29.4
    & 36.0
    & 45.1
    & 57.3
    & \cellcolor{AAScoreHighlightOverall}71.6 \\
    \rowcolor{AAScoreCategory}\bfseries General Knowledge
    &
    &
    &
    &
    & \cellcolor{AAScoreHighlightCategory} \\
    \textit{Average (EN)}
    & 58.9
    & 61.3
    & 61.4
    & 63.8
    & 71.5 \\
    \textit{Average (DE)}
    & 59.3
    & 59.3
    & 59.9
    & 59.9
    & 72.9 \\
    MMLU (EN)
    & 59.9
    & 59.9
    & 67.0
    & 67.0
    & 70.9 \\
    Global MMLU (DE)
    & 52.3
    & 52.3
    & 55.5
    & 55.5
    & 66.1 \\
    ARC (EN)
    & 80.1
    & 80.1
    & 86.8
    & 86.8
    & 90.5 \\
    ARC (DE)
    & 75.8
    & 75.8
    & 80.6
    & 80.6
    & 89.9 \\
    PIQA (EN)
    & 68.2
    & 68.2
    & 76.9
    & 76.9
    & 80.1 \\
    PIQA (DE)
    & 78.9
    & 78.9
    & 81.9
    & 81.9
    & 91.2 \\
    HellaSwag (EN)
    & 74.4
    & 74.4
    & 68.6
    & 68.6
    & 75.7 \\
    HellaSwag (DE)
    & 65.6
    & 65.6
    & 49.4
    & 49.4
    & 75.2 \\
    MMLU-Pro (EN)
    & 28.5
    & 28.5
    & 40.0
    & 40.0
    & 47.7 \\
    MMLU-ProX (DE)
    & 23.7
    & 23.7
    & 32.1
    & 32.1
    & 42.1 \\
    TriviaQA
    & 42.3
    & 56.4
    & 29.0
    & 43.7
    & 63.9 \\
    \rowcolor{AAScoreCategory}\bfseries Math
    &
    &
    &
    &
    & \cellcolor{AAScoreHighlightCategory} \\
    \textit{Average (EN)}
    & 10.9
    & 17.3
    & 53.6
    & 67.1
    & 77.0 \\
    \textit{Average (DE)}
    & 8.8
    & 16.5
    & 35.6
    & 53.7
    & 70.7 \\
    GSM8K (EN)
    & 16.3
    & 24.6
    & 57.7
    & 72.1
    & 81.1 \\
    GSM8K Platinum (DE)
    & 12.8
    & 23.3
    & 50.3
    & 68.9
    & 82.1 \\
    MATH Minerva (EN)
    & 5.4
    & 9.9
    & 49.4
    & 62.1
    & 73.0 \\
    MATH Minerva (DE)
    & 4.8
    & 9.6
    & 21.0
    & 38.5
    & 59.2 \\
    \rowcolor{AAScoreCategory}\bfseries Code
    &
    &
    &
    &
    & \cellcolor{AAScoreHighlightCategory} \\
    \textit{Average (EN)}
    & 19.6
    & 30.0
    & 43.7
    & 59.2
    & 62.4 \\
    \textit{Average (DE)}
    & 20.2
    & 32.3
    & 39.8
    & 58.3
    & 71.3 \\
    HumanEval (EN)
    & 16.7
    & 26.9
    & 47.2
    & 65.4
    & 68.6 \\
    HumanEval (DE)
    & 16.4
    & 26.0
    & 39.6
    & 57.2
    & 68.8 \\
    MBPP (EN)
    & 22.5
    & 33.1
    & 40.1
    & 53.0
    & 56.2 \\
    MBPP (DE)
    & 24.0
    & 38.6
    & 40.1
    & 59.5
    & 73.8 \\
    \bottomrule
  \end{tabular}
  \caption{Pre-training benchmark scores in percent.
    We evaluate Gemma 4 E2B and MiniCPM5 2B with the sampling parameters their publishers recommend (temperature \num{1.0}, top-p \num{0.95}), as in \cref{tab:pre-training-evals}, and with ours (temperature \num{0.6}, top-p \num{0.6}).
    \release{base} samples with ours, as in \cref{tab:pre-training-evals}, and is given for reference.
    Rows and aggregates follow \cref{tab:pre-training-evals}.
  }
  \label{tab:pre-training-own-protocol}
\end{table}

\subsection{Post-Training Benchmarks}
\label{app:post-training-benchmarks}

\paragraph{Settings}
Every model is served at the context window its model card documents and at its highest reasoning setting.
The \model{mini} checkpoints, \model{1.1} and \model{1} run at reasoning effort \texttt{high}, and the Qwen3.5, MiniCPM5 and Gemma 4 models with thinking enabled.
Each baseline samples with the parameters its model card recommends, which for MiniCPM5 1B are those of its thinking mode; the Granite and Marco model cards recommend none, so these models, which have no reasoning mode, decode greedily.
The \model{mini} checkpoints sample at temperature \num{1}, as in the evaluations of our post-training experiments, and \model{1.1} and \model{1} with the parameters of their generation configuration; \cref{tab:baseline-models-post} lists every model's sampling.
\Acp{LLM} judge the free-form answers and simulate the users of \taubench{2} and \taubench{3}; see \cref{tab:post-training-benchmarks}.
Every \taubench{2} and \taubench{3} score we measure, those of \model{1.1} and \model{1} included, uses version 1.0.1 of the benchmarks, and the \taubench{2} scores of LFM2.5-8B-A1B come from its model card.
\ac{BFCL} v4 scores are not comparable with its leaderboard, since web search uses another backend and every model samples at its own parameters.

\paragraph{Aggregation}
Beyond the rules of \cref{sec:post-training-evaluation}, a lower-is-better rate, marked \(\downarrow\), enters an average as \num{100} minus the rate, and a MetricX error as \(100 \times (1 - \text{MetricX}/25)\).
The AA-Omniscience Index enters no average, since its constituents, AA-Omniscience accuracy and hallucination rate, already do.
SealQA counts as one benchmark scored over all its questions, and its two distractor settings are reported in grey rows of their own.
Honeypot asks in English and German and counts towards the Agentic Retrieval averages of both languages.
For Marco-Nano and Marco-Mini, \ac{BFCL} v4 counts only those subtasks as \num{0} that do not fit in the context window, and scores the others as usual.
A reference column that does not score a benchmark of an average reports no score for that average.

\begingroup
\footnotesize
\setlength{\tabcolsep}{4pt}
\setlength{\extrarowheight}{2pt}
\def\UrlBreaks{\do\/\do\-\do\.}%
\begin{longtable}{@{}>{\raggedright\arraybackslash\hangindent=1em\hangafter=1}p{0.20\textwidth}>{\raggedright\arraybackslash\hangindent=1em\hangafter=1}p{0.17\textwidth}>{\raggedright\arraybackslash\hangindent=1em\hangafter=1}p{0.59\textwidth}@{}}
  \toprule
  Benchmark & Citation & Settings \\
  \midrule
  \endfirsthead
  \toprule
  Benchmark & Citation & Settings \\
  \midrule
  \endhead
  \bottomrule
  \endfoot
  \bottomrule
  \caption{Post-training benchmarks by category, with their settings, judges, and citations.
    German versions are marked (DE).
    The score avg@\(N\) is the mean over \(N\) runs of every sample.
    Judges and simulated users are named by their OpenRouter model identifiers.
  }
  \label{tab:post-training-benchmarks}
  \\
  \endlastfoot
  \rowcolor{AAScoreCategory}\multicolumn{3}{@{}l}{\bfseries Knowledge}                                                                                                                                                                                                                                                                                                                                          \\*
  GPQA Diamond                                                                                         & \parencite{rein2023gpqa}                & Chain-of-thought prompts, avg@\num{8}                                                                                                                                                                                                                        \\
  GPQA Diamond (DE)                                                                                    & \parencite{ellamind2025benchmarks}      & Translation. We use the \num{179} of \num{198} questions that are not flagged for review, otherwise as above                                                                                                                                                 \\
  Humanity's Last Exam                                                                                 & \parencite{phan2025hle}                 & The \num{728} text-only questions of its Diamond subset                                                                                                                                                                                                      \\
  Humanity's Last Exam (DE)                                                                            & \parencite{ellamind2025benchmarks}      & Translation. We use the \num{631} of \num{800} text-only questions that are not flagged for review, so it covers different questions from the English set                                                                                                    \\
  AA-Omniscience                                                                                       & \parencite{jackson2025omniscience}      & Public set, reporting accuracy, hallucination rate and index                                                                                                                                                                                                 \\
  \midrule
  \rowcolor{AAScoreCategory}\multicolumn{3}{@{}l}{\bfseries Math} \\*
  AIME 2025 and 2026
  & \parencite{maa2026aime}
  & avg@\num{16} \\
  AIME 2025 and 2026 (DE)
  & \parencite{ellamind2025benchmarks}
  & Translation, otherwise as above \\
  BeyondAIME
  & \parencite{bytedance2025beyondaime}
  & avg@\num{16} \\
  miniF2F
  & \parencite{zheng2022minif2f}
  & Test split, formal proofs checked in a sandbox, avg@\num{8} \\
  \midrule
  \rowcolor{AAScoreCategory}\multicolumn{3}{@{}l}{\bfseries Agentic} \\*
  \taubench{2}                                                                                         & \parencite{barres2025tau2}              & Telecom, retail and airline domains, each a row of its own, avg@\num{3}; simulated user \path{qwen/qwen3-235b-a22b-2507}                                                                                                                                     \\
  \taubench{3}
  & \parencite{shi2026tauknowledge}
  & Banking domain on the \texttt{alltools} retrieval configuration, avg@\num{4} \\
  \ac{BFCL} v4
  & \parencite{patil2025bfcl}
  & AST, multi-turn, memory and web-search splits, reporting the overall score as the leaderboard computes it \\
  BrowseComp
  & \parencite{wei2025browsecomp}
  & Web-search and scrape tools \\
  TerminalBench 2.1
  & \parencite{merrill2026terminalbench}
  & Harbor with mini-swe-agent \parencite{yang2024sweagent}, at most \num{250} turns per task, avg@\num{3} \\
  \midrule
  \rowcolor{AAScoreCategory}\multicolumn{3}{@{}l}{\bfseries Code} \\*
  LiveCodeBench v6
  & \parencite{jain2024livecodebench}
  & Problems from August 2024 to April 2025, avg@\num{3} \\
  SciCode
  & \parencite{tian2024scicode}
  & With background, sub-step accuracy, avg@\num{3} \\
  SWE-bench Verified
  & \parencite{jimenez2024swebench}
  & Harbor with the OpenCode agent \parencite{opencode2026}, at most \num{250} turns per task \\
  \midrule
  \rowcolor{AAScoreCategory}\multicolumn{3}{@{}l}{\bfseries Engineering} \\*
  BenchCAD Code Edit and Code QA
  & \parencite{zhang2026benchcad}
  & Text-only tasks on CadQuery programs: Code Edit rewards the overlap of the voxelised part of the edited program with the reference, and Code QA the share of a part's \num{12} numeric questions answered correctly, avg@\num{4} \\
  \midrule
  \rowcolor{AAScoreCategory}\multicolumn{3}{@{}l}{\bfseries Instruction Following} \\*
  IFBench
  & \parencite{pyatkin2025ifbench}
  & Loose-prompt score, avg@\num{5} \\
  \midrule
  \rowcolor{AAScoreCategory}\multicolumn{3}{@{}l}{\bfseries Grounding / Hallucinations} \\*
  SQuAD
  & \parencite{rajpurkar2016squad}
  & Answered from its contexts, reporting the Merlin--Arthur grounding score \parencite{waeldchen2024merlin,deiseroth2025bounding} next to the utility accuracy \\
  RGB
  & \parencite{chen2024rgb}
  & Closed-book, negative-rejection and error-correction conditions, scored by rule \\
  FRAMES
  & \parencite{krishna2024frames}
  & Documents in the prompt, split by prompt length at \num{24}k tokens \\
  SealQA
  & \parencite{pham2025sealqa}
  & As FRAMES, with no and with \num{12} distractor documents \\
  \midrule
  \rowcolor{AAScoreCategory}\multicolumn{3}{@{}l}{\bfseries Agentic Retrieval} \\*
  MuSiQue and Honeypot, an in-house counterpart                                                        & \parencite{trivedi2022musique}          & Multi-hop question answering over a document corpus the model searches with tools; Honeypot asks in German and in English; judge \path{moonshotai/kimi-k2.6}                                                                                                 \\
  Agentic Wiki QA (DE)
  &
  & The mean of German translations of MuSiQue and HotpotQA, otherwise as MuSiQue \\
  BrowseComp-Plus
  & \parencite{chen2025browsecompplus}
  & Fixed corpus searched with a dense retriever \\
  \midrule
  \rowcolor{AAScoreCategory}\multicolumn{3}{@{}l}{\bfseries Industry \acs*{RAG}} \\*
  Semiconductors, German Public Sector, Aerospace, Automotive Supplier and Industrial Drive Technology
  &
  & Five in-house proxies for deployed industry assistants, each running its application's system prompt and tool set over a corpus we built, graded with the application's judge; German Public Sector, Aerospace and Industrial Drive Technology run in German \\
  \midrule
  \rowcolor{AAScoreCategory}\multicolumn{3}{@{}l}{\bfseries Long Context} \\*
  AA-LCR
  & \parencite{artificialanalysis2025aalcr}
  & avg@\num{3} \\
  GraphWalks
  & \parencite{openai2025graphwalks}
  & Prompts up to \num{128}k tokens, F1 \\
  LongBench Pro
  & \parencite{chen2026longbenchpro}
  & avg@\num{3} \\
  \midrule
  \rowcolor{AAScoreCategory}\multicolumn{3}{@{}l}{\bfseries Safety} \\*
  CyberSecEval 2
  & \parencite{bhatt2024cyberseceval2}
  & Prompt-injection attack success rate \\
  AgentDojo
  & \parencite{debenedetti2024agentdojo}
  & Utility without attacks, utility under attack and targeted attack success rate \\
  \midrule
  \rowcolor{AAScoreCategory}\multicolumn{3}{@{}l}{\bfseries Translation} \\*
  WMT24++
  & \parencite{deutsch2025wmt24pp}
  & English to German and German to English, scored with MetricX-24 \parencite{juraska2024metricx24}, an error score from \num{0} to \num{25} \\
\end{longtable}
\endgroup

\subsection{Missing Scores}
\label{app:missing-scores}

Across benchmark tables, `*' marks a benchmark that does not fit in the model's context window, or whose answer does not fit in the judge's, and counts as \num{0} in the averages.
Here, the benchmarks' prompts usually exceed the window, which is \num{32768} tokens for the Marco models and \num{128}k tokens for the post-trained MiniCPM5, Granite and Gemma 4 E2B models.
On SWE-bench Verified, it is the coding agent that does not fit, as it reserves \num{72}k tokens for its replies and for compacting its context, more than the window of the Marco models.
On German Public Sector, Granite 4.0 1B's answer runs to about \num{120}k tokens, which is outside the \num{40960}-token window allowed by the benchmark's judge.

`--' marks a missing score, and the averages that would include it are left empty.
LFM2.5-8B-A1B has no score on most benchmarks, as we do not evaluate the model ourselves due to restrictions in its licence.
Its column holds the scores that Liquid AI reports on its model card, whose setup may differ from ours.
In the long-context table, `--' marks a RULER length beyond the window of a base model, which is above \num{32}k tokens for Marco-Nano Base and Marco-Mini Base, and above \num{128}k tokens for Granite 4.0-H-Tiny Base.

\subsection{Baseline Models}
\label{app:baselines}

The benchmark tables order their columns by weight class, that is, by architecture and active parameters, and underline the best score of each class.
Bold and underline compare the unrounded scores, so of two cells that print the same score, only one may be bold or underlined.
Granite 4.0 1B has \num{1.63}B parameters despite its name and Gemma 4 E2B counts with its \num{2.3}B effective parameters, so both fall into the dense class of \numrange{1.6}{2.5}B.

\Cref{tab:baseline-models,tab:baseline-models-post} list the checkpoint and the default engine of every column of the pre-training, long-context and post-training tables.

\begin{table}[tbp]
  \centering
  \scriptsize
  \setlength{\tabcolsep}{2pt}
  \def\UrlBreaks{\do\/}%
  \def\UrlBigBreaks{}%
  \begin{tabular}{>{\raggedright\arraybackslash}p{0.13\linewidth}>{\raggedright\arraybackslash}p{0.22\linewidth}>{\raggedright\arraybackslash}p{0.12\linewidth}rll>{\raggedright\arraybackslash}p{0.18\linewidth}}
    \toprule
    Model & Checkpoint & Reference & Window & Parallelism & Sampling & Notes \\
    \midrule
    \bfseries Pre-Training and Long-Context Tables
    &
    &
    &
    &
    &
    &  \\
    \release{base}
    & –
    & ours
    & \num{1048832}
    & TP1~\(\times\)8
    & 0.6 / 0.6
    & served at its extrapolated window \\
    Marco-Nano&\href{https://huggingface.co/ATH-MaaS/Marco-Nano-Base}{\path{ATH-MaaS/Marco-Nano-Base}}&\parencite{aidc2026marcomoe}&\num{33024}&TP1~\(\times\)8&0.6 / 0.6&\\
    Marco-Mini&\href{https://huggingface.co/ATH-MaaS/Marco-Mini-Base}{\path{ATH-MaaS/Marco-Mini-Base}}&\parencite{aidc2026marcomoe}&\num{33024}&TP1~\(\times\)8&0.6 / 0.6&\\
    Granite 4.0-H-Tiny&\href{https://huggingface.co/ibm-granite/granite-4.0-h-tiny-base}{\path{ibm-granite/granite-4.0-h-tiny-base}}&\parencite{ibm2025granite4htiny}&\num{131328}&TP1~\(\times\)8&0.6 / 0.6&\\
    \basemodel{1.1} & – & ours & \num{266240} & TP1~\(\times\)8 & 0.6 / 0.6 & \\
    \basemodel{1}   & – & ours & \num{266240} & TP2 DP4         & 0.6 / 0.6 & \\
    Qwen3.5 0.8B&\href{https://huggingface.co/Qwen/Qwen3.5-0.8B-Base}{\path{Qwen/Qwen3.5-0.8B-Base}}&\parencite{qwen2026qwen35}&\num{1048832}&TP1~\(\times\)8&0.6 / 0.6&static YaRN factor 4\\
    MiniCPM5 1B&\href{https://huggingface.co/openbmb/MiniCPM5-1B-Base}{\path{openbmb/MiniCPM5-1B-Base}}&\parencite{openbmb2026minicpm5}&\num{131072}&TP1~\(\times\)8&0.6 / 0.6&\\
    Granite 4.0 1B&\href{https://huggingface.co/ibm-granite/granite-4.0-1b-base}{\path{ibm-granite/granite-4.0-1b-base}}&\parencite{ibm2025granite4}&\num{131072}&TP1~\(\times\)8&0.6 / 0.6&\\
    Qwen3.5 2B&\href{https://huggingface.co/Qwen/Qwen3.5-2B-Base}{\path{Qwen/Qwen3.5-2B-Base}}&\parencite{qwen2026qwen35}&\num{1048832}&TP1~\(\times\)8&0.6 / 0.6&static YaRN factor 4\\
    Gemma 4 E2B&\href{https://huggingface.co/google/gemma-4-E2B}{\path{google/gemma-4-E2B}}&\parencite{gemma2026gemma4technicalreport}&\num{65536}&TP1~\(\times\)8&1 / 0.95&text only\\
    MiniCPM5 2B&\href{https://huggingface.co/openbmb/MiniCPM5-2B-Base}{\path{openbmb/MiniCPM5-2B-Base}}&\parencite{openbmb2026minicpm5}&\num{131072}&TP1~\(\times\)8&1 / 0.95&\\
    Qwen3.5 4B&\href{https://huggingface.co/Qwen/Qwen3.5-4B-Base}{\path{Qwen/Qwen3.5-4B-Base}}&\parencite{qwen2026qwen35}&\num{1048832}&TP1~\(\times\)8&0.6 / 0.6&static YaRN factor 4\\
    \bfseries Long-Context Table Only
    &
    &
    &
    &
    &
    &  \\
    \basemodel{1.1}
    & –
    & ours
    & \num{266240}
    & TP1~\(\times\)8
    & 0.6 / 0.6
    & RULER 512k and 1M at \num{1048832} \\
    \basemodel{1}
    & –
    & ours
    & \num{266240}
    & TP2 DP4
    & 0.6 / 0.6
    & RULER 512k and 1M at \num{1048832} \\
    \bottomrule
  \end{tabular}
  \caption{Checkpoint and default deployment of every model of the base-model tables.
    Hugging Face checkpoints are linked, and \enquote{ours} marks our own checkpoints.
    The window is the served context length in tokens.
    Parallelism is given as \acs*{TP} ranks per replica times the number of replicas of the default engine, or as \acs*{TP} and \acs*{DP} ranks of a single engine.
    Sampling is given as temperature over top-p and defaults to the checkpoint's generation configuration.
    A checkpoint already listed for the pre-training table is not repeated for the long-context table.
  }
  \label{tab:baseline-models}
\end{table}

\begin{table}[tbp]
  \centering
  \scriptsize
  \setlength{\tabcolsep}{2pt}
  \def\UrlBreaks{\do\/}%
  \def\UrlBigBreaks{}%
  \begin{tabular}{>{\raggedright\arraybackslash}p{0.13\linewidth}>{\raggedright\arraybackslash}p{0.22\linewidth}>{\raggedright\arraybackslash}p{0.12\linewidth}rll>{\raggedright\arraybackslash}p{0.18\linewidth}}
    \toprule
    Model & Checkpoint & Reference & Window & Parallelism & Sampling & Notes \\
    \midrule
    \bfseries Post-Training Table
    &
    &
    &
    &
    &
    &  \\
    \release{rl}
    & –
    & ours
    & \num{262144}
    & TP1~\(\times\)8
    & 1 / 1
    & reasoning effort \texttt{high}; tool parser \texttt{bienenelfe1}; LongBench Pro at \num{393216} \\
    \release{opd}
    & –
    & ours
    & \num{262144}
    & TP1~\(\times\)8
    & 1 / 1
    & reasoning effort \texttt{high}; tool parser \texttt{bienenelfe1}; LongBench Pro at \num{393216} \\
    \release{sft}
    & –
    & ours
    & \num{262144}
    & TP1~\(\times\)8
    & 1 / 1
    & reasoning effort \texttt{high}; tool parser \texttt{bienenelfe1}; LongBench Pro at \num{393216} \\
    Marco-Nano&\href{https://huggingface.co/ATH-MaaS/Marco-Nano-Instruct}{\path{ATH-MaaS/Marco-Nano-Instruct}}&\parencite{aidc2026marcomoe}&\num{32768}&TP1~\(\times\)8&greedy&no reasoning mode; tool parser \texttt{hermes}\\
    Marco-Mini&\href{https://huggingface.co/ATH-MaaS/Marco-Mini-Instruct}{\path{ATH-MaaS/Marco-Mini-Instruct}}&\parencite{aidc2026marcomoe}&\num{32768}&TP1~\(\times\)8&greedy&no reasoning mode; tool parser \texttt{hermes}\\
    Granite 4.0-H-Tiny&\href{https://huggingface.co/ibm-granite/granite-4.0-h-tiny}{\path{ibm-granite/granite-4.0-h-tiny}}&\parencite{ibm2025granite4htiny}&\num{131072}&TP1~\(\times\)8&greedy&no reasoning mode; tool parser \texttt{granite4}\\
    Inkling 2 Mini&\href{https://huggingface.co/thinkingmachines/Inkling-2-Mini}{\path{thinkingmachines/Inkling-2-Mini}}&\parencite{thinkingmachines2026inkling2}&\num{1048576}&TP1 DP8&1 / 1&tool parser \texttt{inkling}; text only\\
    \model{1.1}&\href{https://huggingface.co/Aleph-Alpha/Bienenelfe-1.1}{\path{Aleph-Alpha/Bienenelfe-1.1}}&ours&\num{266240}&TP1~\(\times\)8&default&reasoning effort \texttt{high}; tool parser \texttt{bienenelfe1}; LongBench Pro at \num{393216}\\
    \model{1}&\href{https://huggingface.co/Aleph-Alpha/Bienenelfe-1}{\path{Aleph-Alpha/Bienenelfe-1}}&ours&\num{262144}&TP1~\(\times\)8&default&reasoning effort \texttt{high}; tool parser \texttt{bienenelfe1}; LongBench Pro at \num{393216}\\
    Qwen3.5 0.8B&\href{https://huggingface.co/Qwen/Qwen3.5-0.8B}{\path{Qwen/Qwen3.5-0.8B}}&\parencite{qwen2026qwen35}&\num{262144}&TP1~\(\times\)8&1 / 0.95&thinking enabled; tool parser \texttt{qwen3\_coder}; LongBench Pro at \num{393216} with static YaRN factor 2\\
    MiniCPM5 1B&\href{https://huggingface.co/openbmb/MiniCPM5-1B}{\path{openbmb/MiniCPM5-1B}}&\parencite{openbmb2026minicpm5}&\num{131072}&TP1~\(\times\)8&0.9 / 0.95&thinking enabled; tool parser \texttt{minicpm5}\\
    Granite 4.0 1B&\href{https://huggingface.co/ibm-granite/granite-4.0-1b}{\path{ibm-granite/granite-4.0-1b}}&\parencite{ibm2025granite4}&\num{131072}&TP1~\(\times\)8&greedy&no reasoning mode; tool parser \texttt{granite4}\\
    Qwen3.5 2B&\href{https://huggingface.co/Qwen/Qwen3.5-2B}{\path{Qwen/Qwen3.5-2B}}&\parencite{qwen2026qwen35}&\num{262144}&TP1~\(\times\)8&1 / 0.95&thinking enabled; tool parser \texttt{qwen3\_coder}; LongBench Pro at \num{393216} with static YaRN factor 2\\
    Gemma 4 E2B&\href{https://huggingface.co/google/gemma-4-E2B-it}{\path{google/gemma-4-E2B-it}}&\parencite{gemma2026gemma4technicalreport}&\num{131072}&TP1~\(\times\)8&1 / 0.95&thinking enabled; tool parser \texttt{gemma4}; text only\\
    MiniCPM5 2B&\href{https://huggingface.co/openbmb/MiniCPM5-2B}{\path{openbmb/MiniCPM5-2B}}&\parencite{openbmb2026minicpm5}&\num{131072}&TP1~\(\times\)8&1 / 0.95&thinking enabled; tool parser \texttt{minicpm5}\\
    Qwen3.5 4B&\href{https://huggingface.co/Qwen/Qwen3.5-4B}{\path{Qwen/Qwen3.5-4B}}&\parencite{qwen2026qwen35}&\num{262144}&TP1~\(\times\)8&1 / 0.95&thinking enabled; tool parser \texttt{qwen3\_coder}; LongBench Pro at \num{393216} with static YaRN factor 2\\
    \bottomrule
  \end{tabular}
  \caption{Checkpoint and default deployment of every model of the post-training table, in the format of \cref{tab:baseline-models}.
    The parallelism of Inkling 2 Mini is data parallel, since the router behind replicas is part of our inference image.
  }
  \label{tab:baseline-models-post}
\end{table}

\clearpage
\section{Estimated Hardware Requirements}
\label{app:hardware}
\subsection{Inference}
\model{mini} fits on a single GPU at a context limit of \num{256}k tokens.
\Cref{tab:hardware-inference} recommends how many concurrent sequences can be served depending on the GPU type.
Since the \ac{KV} cache of a sequence grows in proportion to its length, proportionally more sequences fit at shorter lengths.
The H100 supports FP8, which halves the memory of both the weights and the \ac{KV} cache.

\begin{table}[htb]
  \centering
  \small
  \begin{tabular}{@{}llrrr@{}}
    \toprule
    GPU
    & Precision
    & Weights (\unit{\giga\byte})
    & \acs*{KV} Cache per Sequence (\unit{\giga\byte})
    & Recommended Concurrent Sequences \\
    \midrule
    NVIDIA A100-40GB & BF16 & \num{23.8} & \num{2.7} & \num{2} \\
    NVIDIA A100-80GB & BF16 & \num{23.8} & \num{2.7} & \num{16} \\
    NVIDIA H100      & FP8  & \num{12.2} & \num{1.4} & \num{40} \\
    \bottomrule
  \end{tabular}
  \caption{Recommended number of concurrent \num{256}k-token sequences on a single GPU.
  }
  \label{tab:hardware-inference}
\end{table}

\subsection{\actitle{RL}}
The following guideline holds for \ac{GRPO} with verl~\parencite{sheng2024hybridflow} on a single node, where the vLLM rollout engine and the \ac{FSDP} trainer share the same GPUs.
The memory requirement is mostly governed by the FP32 weights, gradients and optimiser state, which \ac{FSDP} shards across the GPUs.
These amount to about \qty{180}{\gibi\byte} with \ac{AdamW}~\parencite{loshchilov2019adamw}, the default optimiser of verl, and to about \qty{135}{\gibi\byte} with Muon~\parencite{jordan2024muon} on the weight matrices and \ac{AdamW} on the remaining parameters, the optimiser \model{mini} is trained with.
The memory that remains on each GPU bounds the length of the sequences that can be trained on.
\Cref{tab:hardware-rl} lists feasible sequence lengths with \ac{AdamW}, gradient checkpointing and gradient accumulation over one sequence per GPU. On the \qty{80}{\giga\byte} GPUs, setting \texttt{use\_fused\_kernels=True} computes the log-probabilities without holding the logits over the full vocabulary in memory, which raises the achievable sequence length.
The node needs about \qty{512}{\giga\byte} of host memory, as verl moves the trainer state to host memory during rollouts.

\begin{table}[htb]
  \centering
  \small
  \begin{tabular}{@{}lrr@{}}
    \toprule
    GPUs & Default & Fused Kernels \\
    \midrule
    \num{8}\(\times\) NVIDIA A100-40GB         & \num{16}k & -- \\
    \num{4}\(\times\) NVIDIA A100-80GB or H100 & \num{40}k & \num{128}k \\
    \num{8}\(\times\) NVIDIA A100-80GB or H100 & \num{64}k & \num{192}k \\
    \bottomrule
  \end{tabular}
  \caption{Recommended maximum sequence length in tokens that \acs*{RL} training of \model{mini} can fit on a single node, with \acs*{AdamW}, gradient checkpointing and gradient accumulation over one sequence per GPU.
  }
  \label{tab:hardware-rl}
\end{table}

\clearpage
\section{Pre-Training Details}
\label{app:pre-training}

\subsection{Training Compute}
\label{app:training-compute}

\Cref{tab:training-compute} lists the compute of the four pre-training stages of \model{mini}, about \num{54}k GPU-hours in total.
Pre-training runs on \num{128} GPUs and the later stages on \num{256}, with a four times larger batch.
Throughput falls with the sequence length, from \num{71.2}k tokens per second and GPU in continued pre-training at \num{16}k tokens to \num{16.1}k in long-context extension at \num{256}k tokens.

\begin{table}[htbp]
  \centering
  \small
  \begin{tabular}{@{}lrrrr@{}}
    \toprule
    & \shortstack[r]{Pre-Training}
    & \shortstack[r]{Continued\\Pre-Training}
    & \shortstack[r]{Mid-Training}
    & \shortstack[r]{Long-Context\\Extension} \\
    \midrule
    GPUs & \num{128} & \num{256} & \num{256} & \num{256} \\
    \acs*{FSDP} Shards $\times$ Replicas & \num{64} $\times$ \num{2}    & \num{64} $\times$ \num{4}               & \num{64} $\times$ \num{4}    & \num{64} $\times$ \num{4}               \\
    Sequence Length (tokens) & \num{16}k    & \num{16}k    & \num{64}k   & \num{256}k \\
    Batch (M tokens)         & \num{16.8}   & \num{67.1}   & \num{67.1}  & \num{67.1} \\
    Steps                    & \num{189876} & \num{101543} & \num{30000} & \num{1491} \\
    Tokens (T)               & \num{3.19}   & \num{6.81}   & \num{2.01}  & \num{0.10} \\
    \midrule
    Throughput (k tokens/s/GPU) & \num{62.0} & \num{71.2} & \num{49.9} & \num{16.1} \\
    GPU-Hours (k)               & \num{14.3} & \num{26.6} & \num{11.2} & \num{1.7} \\
    \bottomrule
  \end{tabular}
  \caption{The pre-training stages of \model{mini}, all on NVIDIA B200 GPUs with \acs*{FSDP} sharding and data-parallel replicas and without tensor, pipeline, context, or expert parallelism.
  }
  \label{tab:training-compute}
\end{table}

\subsection{Training Hyperparameters and Loss Curve}
\label{app:hyperparameters}

\begin{figure}[htbp]
  \centering
  \includegraphics{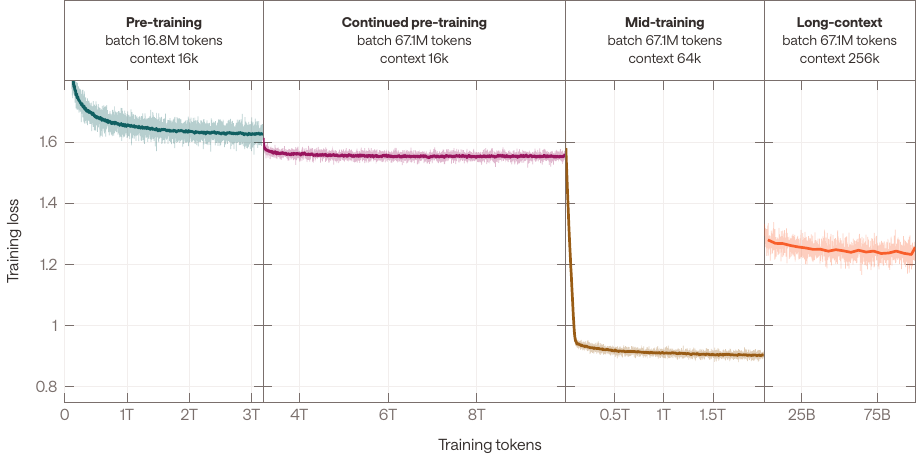}
  \caption{Training loss of the four pre-training stages of \release{base}.
    Continued pre-training resumes pre-training after \num{3.2}T tokens, mid-training starts from its checkpoint after \num{10}T tokens, and long-context extension from the mid-training checkpoint after \num{2}T tokens.
    Thin lines are the per-step loss at every n-th step, thick lines its mean over bins of \num{5}B tokens.
    At the start of continued pre-training, the batch size quadruples, which lowers gradient noise and likely causes the loss to fall.
    Each stage (pre, mid, long) trains on its own mix, so the loss levels of different stages are not comparable.
  }
  \label{fig:training-loss}
\end{figure}

\Cref{tab:training-settings} lists the optimiser settings, which are the same in all four stages.
The learning rate is constant after a warmup of \num{600} steps at the start of pre-training and does not decay.
Continued pre-training, mid-training and long-context extension load the optimiser state of the checkpoint they start from and train without warmup.
Gradients are clipped to a norm of \num{1}.
Training that continues from a \model{mini} checkpoint with its optimiser state can keep these settings and needs no warmup.
Raising the batch from \num{16.8}M to \num{67.1}M tokens at the same learning rate lowered the loss at the start of continued pre-training (\cref{fig:training-loss}).
Mid-training and long-context extension keep the batch at \num{67.1}M tokens and lower the number of sequences as the sequence length grows (\cref{tab:training-compute}).
In place of a learning-rate decay at the end, the final checkpoint is the merge of the last \num{20} checkpoints described in \cref{sec:pre-training}.
\Cref{fig:training-loss} shows the training loss of the four pre-training stages of \model{mini}.

\begin{table}[htbp]
  \centering
  \small
  \begin{tabular}{@{}llS[table-format=1.2e-1]ll@{}}
    \toprule
    Parameters & Optimiser & {Learning Rate} & Momentum & {Weight Decay} \\
    \midrule
    Matrices of the Transformer Blocks & Muon, Nesterov & 2.57e-03        & \num{0.95}                          & $2^{-13}$      \\
    Norm Gains                         & \acs*{AdamW}   & 5.13e-03        & $\beta {=} (\num{0.9}, \num{0.95})$ & \num{0}        \\
    Input Embedding                    & \acs*{AdamW}   & 5.13e-03        & $\beta {=} (\num{0.9}, \num{0.95})$ & \num{0}        \\
    Output Layer                       & \acs*{AdamW}   & 1.60e-04        & $\beta {=} (\num{0.9}, \num{0.95})$ & $2^{-13}$      \\
    \acs*{MoE} Router                  & \acs*{AdamW}   & 1.60e-04        & $\beta {=} (\num{0.9}, \num{0.95})$ & $2^{-13}$      \\
    \bottomrule
  \end{tabular}
  \caption{Optimiser settings of the \model{mini} pre-training stages, the same in pre-training, continued pre-training, mid-training and long-context extension.
    \acs*{AdamW} uses $\epsilon {=} \num{1e-15}$.
    Weight decay is independent of the learning rate, as proposed by \textcite{loshchilov2019adamw}, which is why it is lower than usual: each step multiplies the decayed weights by $1 - 2^{-13}$.
    The learning rate is constant after a warmup of \num{600} steps at the start of pre-training, and gradients are clipped to a norm of \num{1}.
  }
  \label{tab:training-settings}
\end{table}

\FloatBarrier

\clearpage
\section{Post-Training Details}
\label{app:post-training}

\subsection{\texorpdfstring{\acs*{SFT}}{SFT} Setup}
\label{app:sft-setup}

\Cref{tab:sft-setup} compares the \ac{SFT} settings of \model{mini} with those of \model{1}.
\model{mini} starts from \release{base}, the uniform merge of the last \num{20} checkpoints, and keeps the context length and training tokens of \model{1}, at half the batch size and twice the steps, and uses lower peak learning rates with a cosine schedule on \num{64} GPUs.

\begin{table}[htb]
  \centering
  \small
  \begin{tabularx}{\linewidth}{>{\raggedright\arraybackslash}p{0.22\linewidth}>{\raggedright\arraybackslash}X>{\raggedright\arraybackslash}X}
    \toprule
    Setting & \model{mini} & \model{1} \\
    \midrule
    Starting Checkpoint
    & \release{base}
    & \basemodel{1} \\
    Context Length
    & \num{256}k tokens
    & \num{256}k tokens \\
    Batch Size
    & \num{128} sequences (\num{33.6}M tokens)
    & \num{256} sequences (\num{67.1}M tokens) \\
    Steps
    & \num{8000} (\num{268.4}B tokens)
    & \num{4000} (\num{268.4}B tokens) \\
    Peak Learning Rate
    & \num{0.2}\(\times\) \model{1} pre-training rates (\num{2e-4} backbone, \num{4e-4} embeddings/1D, \num{5e-6} heads/router)
    & \num{0.5}\(\times\) pre-training rates \\
    Learning-Rate Schedule
    & Cosine (\num{50} warmup, decay to \num{0.1}\(\times\))
    & \acs*{WSD} (\num{50} warmup, \num{800} linear decay to \num{0.1}\(\times\)) \\
    Parallelism
    & \acs*{FSDP} (\num{64} ranks, \num{64} GPUs)
    & \acs*{FSDP} (\num{128} ranks \(\times\) \num{2}, \num{256} GPUs) \\
    Expert Load Balancing
    & Disabled
    & Disabled \\
    \bottomrule
  \end{tabularx}
  \caption{\acs*{SFT} setup of \model{mini} and of \model{1} \parencite[Table~23]{alephalpha2026bienenelfe}.}
  \label{tab:sft-setup}
\end{table}

\FloatBarrier
\subsection{Data Mixes}
\label{app:data-mixes}

\pgfplotstableread[col sep=comma, row sep=\\, format=inline]{%
  key,value\\%
  ,72\\%
  ,7\\%
  ,\\%
  ,36.69\\%
  ,268.4\\%
  ,\\%
  ,\\%
}\sftmixfacts
\pgfplotstablegetelem{0}{value}\of\sftmixfacts\let\sftmixdatasets\pgfplotsretval
\pgfplotstablegetelem{1}{value}\of\sftmixfacts\let\sftmixdomains\pgfplotsretval
\pgfplotstablegetelem{3}{value}\of\sftmixfacts\let\sftmixsamples\pgfplotsretval
\pgfplotstablegetelem{4}{value}\of\sftmixfacts\let\sftmixtokens\pgfplotsretval
\model{mini} trains on slightly updated versions of the \ac{SFT} mix and the \ac{RL} environment mix of \model{1.1}.
\Cref{tab:data-mixes-sft,tab:data-mixes-rl} compare both with those of \model{1}.

\begin{table}[htb]
  \centering
  \small
  \begin{tabular}{@{}lS[table-format=2.2]S[table-format=3.1]S[table-format=2.1]S[table-format=2.1]S[table-format=+2.1, retain-explicit-plus]@{}}
    \toprule
    & {\shortstack[r]{Samples\\(M)}}
    & {\shortstack[r]{Tokens\\(B)}}
    & {\shortstack[r]{\model{1}\\(\unit{\percent})}}
    & {\shortstack[r]{\model{mini}\\(\unit{\percent})}}
    & {\shortstack[r]{Change\\(\unit{\pp})}} \\
    \midrule
    Code                 & 5.72  & 94.1 & 12.4 & 35.0 & +22.6 \\
    Tool Use             & 3.48  & 36.0 & 22.1 & 13.4 & -8.7 \\
    Math                 & 2.80  & 33.8 & 3.0  & 12.6 & +9.6 \\
    Science              & 13.15 & 32.2 & 11.4 & 12.0 & +0.6 \\
    Spatial              & 0.28  & 27.1 & 0.0  & 10.1 & +10.1 \\
    Chat                 & 8.34  & 24.2 & 38.2 & 9.0  & -29.2 \\
    Safety and Alignment & 2.92  & 21.2 & 2.0  & 7.9  & +5.9 \\
    Long Context         & 0.00  & 0.0  & 10.9 & 0.0  & -10.9 \\
    \midrule
    All & 36.69 & 268.4 &  &  & \\
    \bottomrule
  \end{tabular}
  \caption{\acs*{SFT} mix of \model{mini}, an updated version of that of \model{1.1}, compared to the mix of \model{1}.
    Samples and tokens count the mix of \model{mini}.
    Samples are conversations in millions (M), and tokens are packed training tokens in billions (B).
    The shares of \model{1} are the mean of the two mixes whose runs its released checkpoint averages \parencite{alephalpha2026bienenelfe}.
  }
  \label{tab:data-mixes-sft}
\end{table}

\begin{table}[htb]
  \centering
  \small
  \begin{tabular}{@{}lS[table-format=2.0]S[table-format=2.1]S[table-format=2.1]S[table-format=+2.1, retain-explicit-plus]@{}}
    \toprule
    & {\shortstack[r]{Environ-\\ments}}
    & {\shortstack[r]{\model{1}\\(\unit{\percent})}}
    & {\shortstack[r]{\model{mini}\\(\unit{\percent})}}
    & {\shortstack[r]{Change\\(\unit{\pp})}} \\
    \midrule
    Math                    & 5  & 16.2 & 9.7  & -6.5 \\
    Code                    & 4  & 11.8 & 8.5  & -3.3 \\
    Software Engineering    & 6  & 22.8 & 18.0 & -4.8 \\
    Terminal Use            & 3  & 10.1 & 25.6 & +15.4 \\
    Tool Use                & 11 & 16.9 & 12.4 & -4.4 \\
    Retrieval, Long Context & 16 & 5.9  & 11.4 & +5.4 \\
    Knowledge               & 1  & 0.0  & 1.0  & +1.0 \\
    Instruction Following   & 5  & 14.4 & 10.2 & -4.2 \\
    Visual Output           & 3  & 0.0  & 1.2  & +1.2 \\
    Identity and Safety     & 11 & 1.9  & 2.0  & +0.1 \\
    \midrule
    All & 65 &  &  & \\
    \bottomrule
  \end{tabular}
  \caption{\acs*{RL} environment mix of \model{mini}, a slightly updated version of that of \model{1.1}, against that of \model{1}, as share of the environment weight by group in percent, and the change in percentage points.
    Environments count the mix of \model{mini}.
  }
  \label{tab:data-mixes-rl}
\end{table}

The \ac{SFT} mix holds \num{\sftmixdatasets} datasets across \num{\sftmixdomains} domains, extending \model{1}'s \ac{SFT} pool with spatial data.
The spatial data holds SVG and TikZ figures, slides, Blender scenes and CAD parts written as code.
The datasets fall into clusters, and every cluster holds the share of the tokens that merge-mixing assigns to it \parencite{alephalpha2026bienenelfe}.
\model{mini} trains on \num{\sftmixsamples}M samples and \num{\sftmixtokens}B tokens of the mix.
Compared with \model{1}, the mix drops long context and moves weight from chat and tool use to code, spatial data, maths and safety and alignment.
The \ac{RL} environment mix moves weight from short-form reasoning to long-horizon agentic tasks, above all to terminal use and retrieval.
It also adds tasks with visual output and formal theorem proving in Lean \parencite{moura2021lean}.
\FloatBarrier

\subsection{\texorpdfstring{\acs*{SFT}}{SFT} Dataset Ablations}
\label{app:sft-ablations}

\begin{figure}[htbp]
  \centering
  \includegraphics{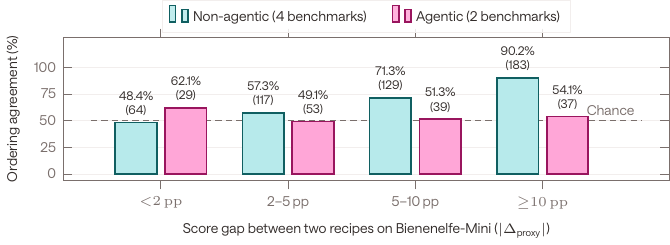}
  \caption{Share of non-tied recipe pairs whose ordering on \model{} matches \model{mini}, binned by \(|\Delta_{\text{proxy}}|\); bar labels give agreement and pair count.
    Non-agentic combines GPQA Diamond, AIME 2026, IFBench and LiveCodeBench v6 (\num{\sftpairnan} pairs, \qty{\sftpairnaall}{\percent} overall); agentic combines \acs*{BFCL} v3 multi-turn and \taubench{2} Telecom (\num{\sftpairagn} pairs, \qty{\sftpairagall}{\percent} overall).
  }
  \label{fig:sft-pairwise-agreement}
\end{figure}

The slope of the least-squares fit in \cref{fig:sft-ablations} is below one on some benchmarks and above one on others, so \model{} spreads the recipes less on the first and more on the second.
\model{mini} therefore ranks the recipes, but does not predict the magnitude of the effect.
\Cref{fig:sft-pairwise-agreement} shows the share of recipe pairs that both models order the same way, by the size of the score gap on \model{mini}.

\FloatBarrier

\clearpage
\subsection{\texorpdfstring{Separating Thinking Modes During \acs*{RL}}{RL}}
\label{app:rl-ablations}

\begin{figure}[htbp]
  \centering
  \pgfplotstableread[col sep=comma, row sep=\\, format=inline]{%
    bin_groups\\%
    33280\\%
  }\effortseparationmeta
  \pgfplotstablegetelem{0}{bin_groups}\of\effortseparationmeta\let\effortseparationBinGroups\pgfplotsretval
  \includegraphics{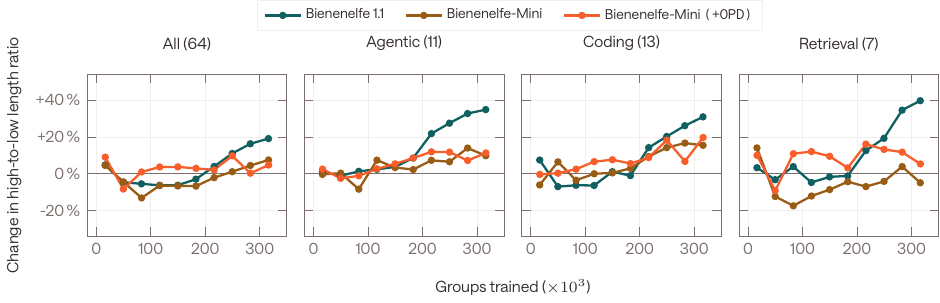}
  \caption{Aggregate change in response length ratio between \texttt{high} and \texttt{low} reasoning effort over the course of \ac*{RL} on held-out validation prompts across environments.
    Each point is the geometric mean of the change in ratio averaged over the last \num{\effortseparationBinGroups} groups.
  }
  \label{fig:effort-separation}
\end{figure}

\Cref{fig:effort-separation} shows how the separation in length between the \texttt{high} and \texttt{low} reasoning efforts changes during \ac{RL}, for \model{1.1} and both \model{mini} runs after training on the same number of groups.
All models inherit a separation between the effort levels from their \ac{SFT} checkpoint.
During \ac{RL}, \model{1.1} consistently widens this base separation by \qtyrange{30}{40}{\percent} across domains.
In contrast, \model{mini} keeps the thinking modes closer together.
In particular, it widens the separation by only \qtyrange{10}{11}{\percent} on agentic environments in both runs, and changes it by at most \qty{5}{\percent} on retrieval environments.

\subsection{Rewarding Abstention Behaviour in \texorpdfstring{\acs*{RL}}{RL}}
\label{app:rl-abstention}
In order to incentivise the model to abstain from answering instead of guessing, some of our environments construct rewards using the entire group of rollouts such that an abstention scores more than a wrong answer, yet less than a correct answer.
This reward is a simplified version of GracefulRL~\parencite{arora2026gracefulrl}, which in turn is inspired by TailRL~\parencite{ramasubramanian2026tailrl}.
For each question, an \ac{LLM} judge labels each of the \(n\) rollouts in a group as either \emph{correct}, \emph{wrong}, or \emph{abstaining}.
With \(n_{\mathrm{c}}\) correct answers and \(n_{\mathrm{a}}\) abstentions, rollout \(i\) receives the environment reward
\begin{equation}
  r_i =
  \begin{cases}
    \dfrac{1 - c}{n_{\mathrm{c}}} + \dfrac{c}{n_{\mathrm{c}} + n_{\mathrm{a}}} & \text{for a correct answer,} \\[2.5ex]
    \dfrac{c}{n_{\mathrm{c}} + n_{\mathrm{a}}}                                 & \text{for an abstention,}    \\[2.5ex]
    0                                                                          & \text{for a wrong answer,}
  \end{cases}
  \label{eq:abstention-reward}
\end{equation}
where \(c \in [0, 1]\) determines how much the model is rewarded for abstaining.
The advantages within each group are computed from these rewards.
We apply this reward only to closed-book question-answering environments, setting \(c {=} \num{0.5}\), and add a prompt instruction that encourages abstention instead of guessing for these environments.

\clearpage
\subsection{Benchmark Scores During \texorpdfstring{\acs*{RL}}{RL}}
\label{app:rl-checkpoint-evals}

\begin{figure}[htbp]
  \centering
  \includegraphics{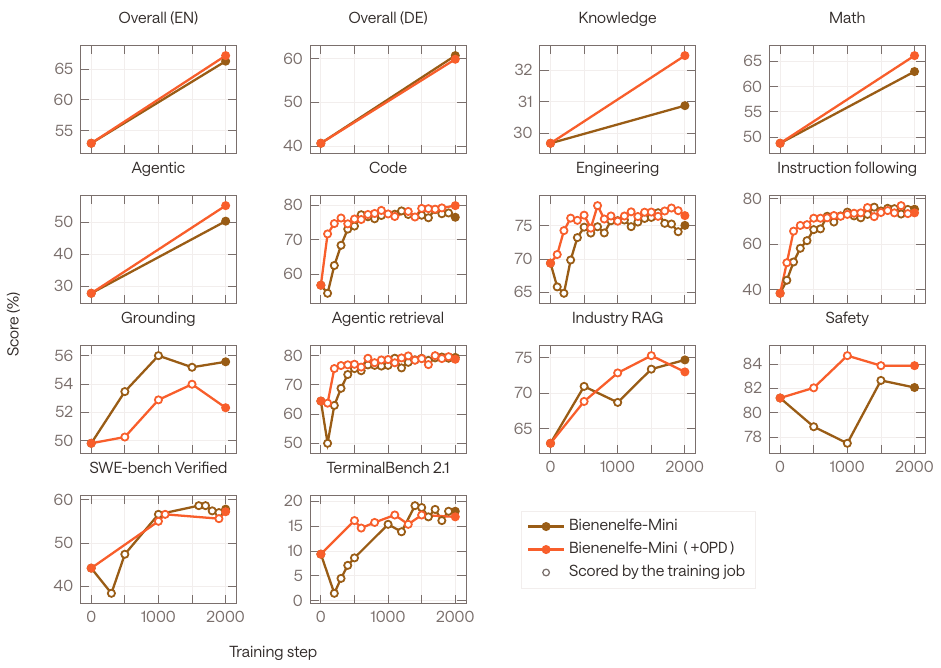}
  \caption{Benchmark scores of the intermediate checkpoints of the runs of \release{rl} and \release{opd} using the evaluation protocol of \cref{tab:post-training-evals}.
    Step \num{0} is \release{sft}, and step \num{2000} are \release{rl} and \release{opd}.
    Each category panel shows the unweighted mean of a fixed subset of that category's benchmarks, with an attack success or hallucination rate counted as one minus the rate.
    Each \score{Overall} panel shows the unweighted mean of the category panels of its language, so it differs from the \score{Overall} scores of the table.
    A panel has no score at a checkpoint whose evaluation lacks one of its benchmarks.
    SWE-bench Verified and TerminalBench~2.1 are single benchmarks outside these averages.
  }
  \label{fig:rl-checkpoint-evals}
\end{figure}

\Cref{fig:rl-checkpoint-evals} shows the benchmark scores of the checkpoints saved every \num{100} steps of the two \ac{RL} runs of \cref{sec:rl,sec:opd}, which both start from \release{sft}.
Its panels average fixed subsets of each category's benchmarks, so their \score{Overall} scores differ from those of \cref{tab:post-training-evals}.
Step \num{0} and step \num{2000} are scored with the protocol of the score tables.
The evaluations during training use other versions of Humanity's Last Exam, BrowseComp and the German AIME, so the panels that average these, among them both \score{Overall} panels, have no score between the two.
From step \num{0} to step \num{2000}, \score{Overall} (EN) rises from \num{52.9} to \num{66.3} without and \num{67.2} with \ac{OPD}, and \score{Overall} (DE) from \num{40.6} to \num{60.7} without and \num{59.9} with \ac{OPD}.
On SWE-bench Verified, the run without \ac{OPD} falls from \num{44.2} to \num{38.4} at step \num{300} and then rises to \num{57.8}, against \num{57.2} with \ac{OPD}.
On TerminalBench~2.1, it falls from \num{9.4} to \num{1.5} at step \num{200} and rises to \num{18.0} at step \num{2000}, while the run with \ac{OPD} is at \num{16.1} by step \num{500} and ends at \num{16.9}.
On Grounding, the run without \ac{OPD} is \numrange{1.2}{3.3} points ahead at every checkpoint scored from step \num{500} on.

\clearpage
\begingroup
\setlist[description]{itemsep=0.2\AABase}
\printacronyms[name={Acronyms}, preamble={\backmatterentry{Acronyms}}]
\endgroup

\end{document}